%% file: main.tex
\RequirePackage{fix-cm}
\RequirePackage{cmap}
\PassOptionsToPackage{table}{xcolor}
\PassOptionsToPackage{hyphens}{url}
\documentclass[10pt,a4paper,copyright]{krafton-ai}
\usepackage{ragged2e}
\usepackage{wrapfig}
\usepackage{needspace}
\usepackage{natbib}
\usepackage[capitalise,noabbrev,nameinlink]{cleveref}
\newcounter{harnessalgorithm}
\crefname{harnessalgorithm}{Algorithm}{Algorithms}
\Crefname{harnessalgorithm}{Algorithm}{Algorithms}
\newsavebox{\physicaltransferbox}
\setcitestyle{numbers,square}
\hypersetup{pdftitle={DexHarness: Harness Learning for Dexterous Manipulation},
  pdfauthor={Dongjae Jeon, Hyunseung Kim, Kangwook Lee},
  pdfsubject={Training and evaluating a generalist harness for dexterous manipulation}}
\SetSymbolFont{operators}{normal}{OT1}{lmr}{m}{n}
\uselogo{}
\paperdate{Technical Report \quad December 24, 2026}
\title{DexHarness: Harness Learning for Dexterous Manipulation}
\author[1,2]{Dongjae Jeon}
\author[1,3]{Hyunseung Kim}
\author[1,4]{Kangwook Lee}
\affil[1]{KRAFTON AI}
\affil[2]{Yonsei University}
\affil[3]{KAIST}
\affil[4]{Ludo Robotics}
\newcommand{\actingmodel}{GPT-6.3 Astra}
\makeatletter
\renewcommand{\maketitle}{%
  \begingroup
    \setlength{\parindent}{0pt}
    {\centering\titlefont\fontsize{21}{25}\selectfont DexHarness: Harness Learning\\for Dexterous Manipulation\par}
    \vskip 11pt
    {\centering\@author\par}
    \vskip 16pt
  \endgroup
  \abscontent
  \thispagestyle{firststyle}}
\makeatother
\newcommand{\base}{\textsc{Base}}

\newcommand{\dex}{DexHarness}
\newcommand{\db}[1]{\textsf{#1}}

\newcommand{\arxivref}[2]{\href{https://arxiv.org/abs/#1}{#2}}
\definecolor{DexBlue}{HTML}{364EAA}
\definecolor{DexInk}{HTML}{23344D}
\definecolor{DexGray}{HTML}{687484}
\definecolor{DexTint}{HTML}{EFF2FB}
\definecolor{DexLine}{HTML}{CFD6E8}
\newcolumntype{L}{>{\raggedright\arraybackslash}X}
\newcolumntype{Y}{>{\centering\arraybackslash}X}
\begin{abstract}
Recent frontier models have demonstrated the ability to control robots directly without a dedicated action model.
However, recent studies have reported limited success on dexterous manipulation tasks that require fine coordination of multiple fingers.
In this work, we investigate whether harness learning can improve the dexterous manipulation capabilities of frontier models without updating their weights.
Inspired by the training paradigm of foundation models, we introduce \textbf{DexHarness}, an agent harness trained in two stages to support a wide range of dexterous manipulation tasks.
During pre-training, a coding agent analyzes execution traces across tasks to develop shared manipulation principles and reusable tools.
During post-training, the agent independently develops task-specific strategies in parallel, which are then integrated into a shared skill library.
Across all 15 DexBench tasks, \dex{} improves the mean success rate of GPT-6.3 Astra from 44.7\% to 76.3\%, substantially outperforming previously reported robot action models.
These gains also carry over to an earlier version of Astra without further harness optimization.
Furthermore, \dex{} transfers to different robot embodiments in both simulation and the real world, despite differences in kinematics, camera configurations, and the number of hands.
Our results suggest that the two-stage training paradigm of foundation models extends to harness learning. We further show that, with a suitable harness, agentic direct control is effective even on challenging dexterous manipulation tasks.
We publicly release our code on the \href{https://krafton.ai/blog/dexharness/}{DexHarness project page}.
\end{abstract}

\begin{document}
\maketitle
\vspace{9pt}
\input{figures/teaser}
\vfill

\clearpage
\tocloftpagestyle{fancy}
\begingroup
\renewcommand{\cftpartfont}{\large\sffamily\bfseries}
\renewcommand{\cftpartpagefont}{\sffamily\bfseries}
\tableofcontents
\endgroup
\clearpage
\section{Introduction}
\label{sec:intro}

Robot foundation models have become a common approach to general-purpose robotic manipulation~\cite{rt2,octo}.
Two prominent examples are $\pi_{0}$~\cite{pi0}, a vision-language-action model (VLA), and DreamZero~\cite{dreamzero}, a world action model (WAM).
Both leverage large-scale pre-training on robot interaction data to learn how to translate visual observations and task instructions into actions.
Recent advances in frontier models have opened up another approach to robotic manipulation.
These models can directly control robot end effectors (EEFs) through tool calls, drawing on their capabilities in visual perception, spatial reasoning, planning, and adaptation to execution feedback~\cite{unexpected,astranomy,galbot,ebench}.
We refer to this approach as \textit{agentic direct control}.
In prior works, this approach outperformed specialized robot foundation models~\cite{unexpected,astranomy}.

However, most studies of agentic direct control have focused on manipulation with parallel-jaw grippers~\cite{unexpected,astranomy,currentdojo}.
Dexterous manipulation poses a harder problem.
Instead of controlling a single gripper opening, the model must coordinate the wrist and individual fingers, establish stable contacts, and maintain those contacts during motion~\cite{zhu2018dexterous,handson}.
Recent evaluations have reported limited success for frontier models on dexterous manipulation benchmarks~\cite{galbot,handson}.
Do these results reflect a limitation of frontier models themselves, or of the harnesses through which they control dexterous hands?

An agent harness is the software that mediates how a model interacts with its environment~\cite{mengharness}.
Even with the same underlying model, the choice of harness can substantially affect performance~\cite{meta,mengharness,pyrua}.
On RoboLab-120, for instance, Astranomy finds that using a persistent agent harness yields a higher success rate than querying GPT-6 Astra directly~\cite{astranomy}.
With a minimal harness (\base{}), GPT-6.3 Astra achieves a higher success rate on a subset of DexBench generalization scenes than any of six reference action models on the full split~\cite{dexbench,dexbenchresults}.
These results motivate us to investigate how much further we can improve dexterous manipulation performance by training the harness alone.

Our goal is to train a single harness that enables a frontier model to perform a wide range of dexterous manipulation tasks.
Like model weights, a harness can be optimized iteratively using feedback from rollouts, a process we refer to as \textit{harness learning}~\cite{meta,robota}.
While gradient-based optimizers update model parameters, a coding agent can examine execution traces and propose revisions to the programs and prompts that constitute the harness.
This analogy suggests that training paradigms developed for foundation models may also be applicable to harness learning.

We draw inspiration from recent approaches to training foundation models, in which researchers first pre-train a shared model on diverse data, independently develop domain-specific experts, and integrate their capabilities into a single model~\cite{deepseekv32,mopd,bar}.
Building on this idea, we introduce \textbf{DexHarness}, an agent harness trained in two stages to support a wide range of dexterous manipulation tasks.
During pre-training, a coding agent develops shared instructions and reusable tools across tasks.
During post-training, it develops task-specific strategies in parallel while keeping the shared instructions and tools fixed.
We then collect these strategies into a common skill library, allowing the model to decide which skills to consult at inference time.
The model weights remain frozen throughout both stages.

In our earlier work~\cite{dexharness}, we explored task-specific harness post-training on two DexBench tasks.
We evaluate DexHarness on all 15 tasks in DexBench~\cite{dexbench} using a random subset of scenes from the generalization split.
With GPT-6.3 Astra, the mean success rate rises from 44.7\% with \base{} to 60.7\% after pre-training and 76.3\% after post-training.
For comparison, OpenWAM alpha achieves 24.8\% on the full split, the highest rate among the six reference action models~\cite{dexbenchresults}.

We also find that DexHarness transfers across models and robot embodiments without further training.
With GPT-6.2 Astra, the mean success rate on DexBench rises from 19.7\% with \base{} to 42.3\% with \dex{}.
On eight tasks from the HandsOn benchmark~\cite{handson}, DexHarness improves the mean success rate from 56.3\% to 67.5\%.
In real-world experiments with a Franka arm, the mean success rate across two dexterous manipulation tasks increases from 40\% to 70\%.

Our results suggest that the two-stage training paradigm used for foundation models also extends to harness learning.
Despite the limited success previously reported for Astra on dexterous manipulation benchmarks~\cite{galbot,handson}, we find that a suitably trained harness enables Astra to perform a wide range of dexterous manipulation tasks through agentic direct control.
We further show that the manipulation principles and task-specific strategies learned in simulation can transfer to a real-world robot.

More broadly, we see harness learning as a promising way to improve robotic manipulation with frontier models.
We release DexHarness and our training framework to enable others to train and extend generalist harnesses for robotic manipulation.

\section{Preliminaries}
\label{sec:preliminaries}

\subsection{Agentic Direct Control}
\label{sec:control}

Consider a robot tasked with placing a block in a bowl.
To grasp the block, the robot must align its parallel-jaw gripper with the block, lower it, and close the jaws.
Vision-language-action models (VLAs) and world action models (WAMs) typically learn such motions from robot trajectories collected through human teleoperation~\citep{pi0,dreamzero}.
Many VLAs pair a pre-trained vision-language model (VLM) with a compact action expert that predicts continuous robot actions.

More recently, general-purpose frontier models have demonstrated the ability to directly control robots across a wide range of manipulation tasks~\citep{unexpected,astranomy}.
These models use visual perception and spatial reasoning to plan their actions and adjust them based on execution feedback.
We refer to \mbox{this approach as \emph{agentic direct control}.}

In agentic direct control, the model observes the scene through the robot's cameras and issues a tool call specifying a Cartesian target for the end effector (EEF).
An inverse kinematics controller translates the target into joint commands.
After each motion, the model uses the resulting observations to determine its next action.
In the RoboCurve example~\citep{robocurvetrace}, GPT-6 Astra grasps the block and transfers it to the bowl without invoking a separate action model.
Here, we distinguish agentic direct control from the more general setting of robot-use agents (RUAs)~\citep{robota}, which may invoke a VLA as a tool to generate actions.

Yet most studies of agentic direct control have focused on parallel-jaw grippers~\citep{unexpected,astranomy}.
Extending this approach to dexterous hands is substantially more challenging.
While a single scalar controls the opening of a parallel-jaw gripper, a dexterous hand requires coordinating multiple fingers in a high-dimensional action space~\citep{zhu2018dexterous}.
This difficulty is reflected in existing evaluations.
GPT-6 Astra averaged 16.6 out of 100 on Galbot's ten dexterous tasks~\citep{galbot}, while GPT-6 achieved 5.2\% success on HandsOn Core-50~\citep{handson}.
It remains unclear, however, whether these results reflect limitations of the models themselves or of the harnesses through which they control dexterous hands.

\subsection{Harness Learning}
\label{sec:optimization}

An agent consists of a model, a harness, and a set of external tools.
The agent interacts with its environment through \emph{external tools}, such as the \texttt{move\_to} command provided by RoboCurve.
The \emph{harness} is the software that connects the model to these tools.
It supplies instructions, formats observations, and executes the model's tool calls.
Representative examples include Codex for Astra~\cite{codexharness} and Claude Code for Fable~\cite{claudecode}.
The harness can also implement its own tools, such as \texttt{apply\_patch} for editing code.

Like model weights, a harness can be optimized iteratively using feedback from rollouts.
We refer to this process as \emph{harness learning} (\cref{fig:harness-training}).
In model training, a gradient-based optimizer updates the model weights.
In harness learning, a coding agent plays a similar role.
Since the harness is itself software, the coding agent can inspect its implementation alongside the rollouts and propose revisions to its instructions and tools to improve task performance.

\input{figures/harness-training}
\clearpage

Meta-Harness~\citep{meta} provides a concrete example of this approach.
Given the source code, scores, and execution traces of previous candidates, a coding agent proposes a new harness.
Each candidate is evaluated on training tasks, and the results inform subsequent revisions.
The two forms of learning can also be combined.
WHALE~\citep{whale}, for instance, jointly optimizes a model and its harness by alternating between weight updates and harness revisions.

In concurrent work, Robota-RSI~\citep{robota} also explores harness learning by post-training a separate harness for each target task.
We instead train a single generalist harness in two stages for a range of dexterous manipulation tasks, keeping the model weights fixed.

\section{DexHarness}
\label{sec:method}

\input{figures/two-stage-training}

\subsection{Overview}
\label{sec:two-stage}

In recent approaches to training foundation models, pre-training establishes a common set of capabilities, while post-training develops domain-specific expertise independently before integrating it into a single model~\citep{deepseekv32,mopd}.
Applying this approach to harness learning requires identifying which components of a harness should be shared across tasks and which should be optimized for individual tasks.

Many dexterous manipulation tasks involve similar physical challenges.
For instance, when picking up and transporting an object, the robot must establish contact, maintain a stable grasp, and prevent slippage.
During \emph{harness pre-training}, a coding agent develops shared instructions that capture the underlying physical principles and reusable tools for operations such as estimating \mbox{3D positions and planning hand motions.}

While the same instructions and tools may be useful across tasks, how the model applies them often depends on the task at hand.
For instance, grasping a drink from a crowded shelf requires avoiding contact with neighboring objects, whereas picking up a thin sheet of paper may require visually verifying that the grasp is secure.
During \emph{harness post-training}, the coding agent develops task-specific strategies in parallel while keeping the shared instructions and tools fixed.

We store the resulting task-specific strategies as skills in a common library.
At inference time, the model decides which skills to consult.
Together, the shared instructions, reusable tools, and skill library constitute DexHarness.
\cref{fig:training} illustrates the overall training pipeline.

\paragraph{Setup.}
We carry out both stages of harness training on DexBench~\citep{dexbench}, a simulation benchmark comprising 15 dexterous manipulation tasks across retail, logistics, manufacturing, and hotel service.
These range from retrieving objects from densely packed shelves and picking up parcels from moving conveyors to inserting connectors and pouring liquids.

For each task, we use half of the \texttt{Train} scenes for harness optimization and the remaining half for validation.
We reserve the generalization (\texttt{GA}) scenes, which introduce novel objects, spatial configurations, or physical properties, for final evaluation.
During harness training, we use \actingmodel{} for both harness optimization and robot control, with reasoning effort set to \texttt{max} and \texttt{medium}, respectively.

\paragraph{Base harness.}
\label{sec:base}
We initialize harness pre-training with \base{}, a simplified version of the agentic harness released by Astranomy~\citep{astranomy}.
It provides the model with four calibrated RGB camera views, proprioception, fingertip contact forces, and execution feedback, along with a simple memory mechanism.
For direct EEF control, the model specifies a target wrist pose and five Cartesian fingertip targets for each hand through \texttt{execute\_goal}.
The model has no access to privileged simulator state or task success signals.
At initialization, the harness contains no task-specific strategies or additional manipulation tools.

\subsection{Harness Pre-Training}
\label{sec:pretrain}
As discussed in \cref{sec:two-stage}, many dexterous manipulation tasks require a common set of physical capabilities.
Much like model pre-training, harness pre-training aims to build a general foundation of tools and guidelines that benefit a wide range of tasks.

A straightforward approach is to collect rollouts from all 15 DexBench tasks in parallel and jointly optimize the harness using a coding agent.
However, this approach can be inefficient for robotic tasks, where large variations in rollout duration create bottlenecks.
Moreover, tasks with already high success rates may offer fewer opportunities for further harness improvement.

To alleviate these issues, we optimize the harness on a batch of $M$ tasks per round (see \cref{fig:curriculum}).
In each round, the coding agent selects tasks with low current success rates and similar rollout durations.
We set $M=2$ throughout our experiments.
\input{figures/adaptive-pretraining}

\paragraph{Optimization procedure.}
For each task in the selected batch, the coding agent analyzes successful and failed rollouts on training scenes, optionally comparing them with demonstrations provided by DexBench.
It then revises the shared instructions and tools, tests physical hypotheses through scripted simulations, and collects new rollouts with the revised harness.
The coding agent iteratively refines its proposal based on observed tool usage, behavioral changes, and remaining failures.

Although each round focuses on a subset of tasks, changes to the shared harness may affect performance on all tasks.
To check for regressions, the coding agent may also run simulations or collect rollouts on tasks outside the current batch.
Furthermore, to preserve the generality of the harness, an independent agent reviews the candidate harnesses for task-specific assumptions and requests revisions when necessary.
In practice, we found that this review helped identify task-specific assumptions in~otherwise~general~instructions~and~tools.

\clearpage
Once the coding agent determines that the candidate is ready for validation, we evaluate it alongside the current harness on the same validation scenes for the selected tasks.
We adopt the candidate if it improves validation performance.
After each accepted revision, we update the success rates of the selected tasks to guide batch~selection~for~the~next~round.

During pre-training, the coding agent optimized the harness on only six of the 15 tasks.
As we show in \cref{sec:results}, this was sufficient to improve overall performance, with gains extending beyond the six tasks selected for optimization.
See \cref{app:optimization} for details of the pre-training procedure.

\subsection{Harness Post-Training}
\label{sec:posttrain}

\paragraph{Task specialization.}
While harness pre-training focuses on developing general capabilities, post-training aims to develop task-specific expertise.
A recent approach to language model post-training is to train domain experts independently and then integrate their capabilities into a single model~\citep{bar,deepseekv4}.
We follow a similar approach by introducing a \emph{skill} for each task: a natural-language document describing how to perform the task, what may go wrong, and how to recover.

The coding agent follows a similar procedure to optimize each skill while keeping the shared instructions and tools fixed.
Since skills are task-specific, post-training can proceed independently and in parallel across tasks.
\cref{app:post-optimization} details the compute budgets and acceptance criteria.

\paragraph{Skill integration.}
We integrate the resulting skills into a single \emph{library}.
We call the resulting generalist harness \textbf{DexHarness}.
At the beginning of each episode, the model receives an index of available skills and decides which ones to consult.
We follow the same procedure when applying \dex{} to other benchmarks or to a real-world robot.

\section{Experiments on DexBench}
\label{sec:results}
\subsection{Main Results}
\label{sec:direct}
To assess how much each training stage contributes to performance, we evaluate \dex{} on all 15 DexBench tasks at initialization (\base{}), after pre-training, and after post-training.

\paragraph{Setup.}\label{sec:protocol}
We evaluate \dex{} on the generalization (\texttt{GA}) split of DexBench v1.0~\citep{dexbench,dataset}.
The tasks remain the same, but the objects, their spatial arrangement, or their physical properties differ from those encountered during harness training.
For each task, we randomly sample 20 scenes from the \texttt{GA} split and evaluate the harness zero-shot on the same scenes at all three stages.
Further details on the evaluation protocol are provided in \cref{app:platforms}.

\input{figures/dexbench-stages}
\clearpage

\paragraph{Results.}

With \actingmodel{}, refining the shared instructions and tools during pre-training raises the mean success rate from 44.7\% to 60.7\%.
Adding task-specific skills during post-training brings it to 76.3\% (\cref{fig:dexbench-stages}a).
We observe the same trend with GPT-6.2 Astra without further harness optimization.
We report results for individual tasks in \cref{app:task-results} and provide qualitative examples in \cref{app:qualitative-dexbench}.

For comparison, \cref{fig:dexbench-stages}b reports the success rates of six multitask action models trained on demonstration data.
With either version of Astra, \dex{} achieves a substantially higher success rate on the GA subset than the best of the six reference action models evaluated on the full split.
These results suggest that agentic direct control can be an effective alternative to dedicated action models for~\mbox{dexterous manipulation}.

\subsection{Tools and Instructions Learned During Pre-Training}
\label{sec:learned}
\input{figures/tool-use-by-domain}
As shown in \cref{fig:dexbench-stages}a, pre-training alone substantially improves performance even without task-specific guidance.
Here, we examine several of the tools and instructions developed during pre-training, many of which are based on simple principles of geometry and physics.
See \cref{app:tools,app:instructions} for further details.

\paragraph{General-purpose tools.}
Early in pre-training, the coding agent finds that many dexterous manipulation tasks require more precise estimates of object positions than the model can readily obtain from images alone.
To this end, it develops several tools to assist the model with visual perception and spatial reasoning.
For instance, \texttt{crop} magnifies a selected region of an image, while \texttt{triangulate} estimates the 3D position of a point from its projections in two camera views, and \texttt{project\_point} projects a 3D point back into each view.

Once incorporated into the harness, these tools are widely used during rollouts (\cref{fig:tool-use-by-domain}).
In particular, the model calls \texttt{triangulate} in every evaluation episode, most frequently in manufacturing tasks requiring precise alignment before insertion.
For example, successive 3D position estimates allow the model to guide a detergent drawer into its opening in a washing machine or a connector into its socket on a refrigerator.

With these basic tools in place, the coding agent turns to motion planning.
Given a desired hand orientation, \texttt{plan\_hand} computes where to place the wrist to bring a particular point, such as a fingertip or the spout of a jug, to a target location.
Another tool, \texttt{plan\_tip}, helps the model determine whether there is enough space to tip a parcel onto its side.

\input{figures/l1-conveyor}
\paragraph{General manipulation principles.}
In addition to manipulation tools, harness pre-training develops general guidelines for grasping and handling objects.
These include when to use different grasp types, such as a \emph{pinch grasp} for precise picking, and how to maintain grasp stability during transport.

One such guideline concerns the grasping of deformable objects.
It simply suggests that deformable objects can often be grasped more easily by pinching a fold.
This simple instruction substantially changed the behavior of the model, as shown in~\cref{fig:conveyor-grasp}.

In the conveyor picking task, the model initially attempted to grasp each passing plastic bag with both hands, an unstable and time-consuming strategy that often led to failure.
With this instruction, the model instead identified a fold in each bag and pinched it with one hand, enabling a faster and more stable grasp.
After pre-training, the success rate increased from 5\% to 75\%.

\clearpage\subsection{Skills Learned During Post-Training}
\label{sec:qualitative}
During post-training, the coding agent analyzes recurring failures in individual tasks and develops skills to address them.
Each skill provides task-specific guidance on what to observe, when to use the available tools, and how to adjust subsequent actions when a motion fails to achieve its intended effect.
The shared instructions and tools acquired during pre-training remain fixed.

\Needspace{22\baselineskip}
\input{figures/bolt-fastening}
Consider, for instance, the task of fastening two bolts on a refrigerator hinge with a power driver.
\mbox{Using} \texttt{plan\_hand}, the model could align the driver tip with each bolt head.
Yet it still struggled to fasten \mbox{the outer bolt}.

When the wrist stopped moving, the driver tip appeared to touch the bolt in the head camera view (\cref{fig:bolt-fastening}a).
The model continued to apply pressure, but the bolt did not move.
A closer look at the simulation revealed that the driver housing had caught on the edge of the open freezer door, leaving a gap between the tip and the bolt (\cref{fig:bolt-fastening}b).

The skill developed during post-training specifies how to detect and recover from this failure.
When the wrist stalls, the model uses \texttt{crop} to inspect a side view of the tip from a wrist camera.
If a gap remains, it retracts the driver and shifts the handle slightly inward, keeping the tip aimed at the bolt.
This allows the driver to clear the door and reach the bolt (\cref{fig:bolt-fastening}c).
The success rate on this task increased from 55\% after pre-training to 80\% after post-training.
\cref{app:skills} presents two additional \mbox{examples of task-specific skills.}

\section{Transfer Beyond DexBench}
\label{sec:transfer}
We next examine whether the gains observed on DexBench
carry over to another simulation benchmark
and to a real-world robot.

\Needspace{24\baselineskip}
\subsection{Transfer to HandsOn}
\label{sec:handson}
\input{tables/04-transfer}

\paragraph{Setup.}
The HandsOn Core-50 suite~\citep{handson} comprises 50 tasks in eight categories, each targeting a different hand skill.
We select one task from each category, giving preference to those with shorter execution times.
We adapt the control interface to HandsOn's action space without adding any HandsOn-specific skills. Following the HandsOn protocol, we evaluate \actingmodel{} with \base{} and \dex{} on ten episodes per task.
See \cref{app:handson} for the evaluation protocol and per-task results.

\paragraph{Results.}
Despite differences in the robot embodiment and control interface, the mean success rate on HandsOn rises from 56.3\% with \base{} to 67.5\% with \dex{} (\cref{tab:transfer}).

\cref{fig:handson-transfer} illustrates this transfer in the \emph{Pass Block} task, where the robot must pass a block from its left hand to its right and place it in a box.
With \base{}, the robot often placed the block on the back of its right hand, where it slipped off during the handover.

With \dex{}, however, the robot briefly held the block with both hands in all episodes, releasing its left-hand grip only after the right hand had secured the block.
This behavior is consistent with a general guideline acquired during pre-training, which \mbox{encourages} a gradual transfer of weight between hands to maintain stable~support~throughout~the~motion.
\mbox{See \cref{app:qualitative-handson} for additional examples.}

\Needspace{20\baselineskip}
\subsection{Transfer to a Real-World Robot}
\label{sec:real}

\begin{lrbox}{\physicaltransferbox}\hyphenpenalty=10000\relax
  \begin{minipage}{0.425\linewidth}
    \input{figures/robot-grid}

    \par\medskip
    \input{tables/05-physical-transfer}
  \end{minipage}
\end{lrbox}

\begin{wrapfigure}{r}{0.425\linewidth}
  \vspace{-\intextsep}
  \noindent\usebox{\physicaltransferbox}\par
  \vspace{\dimexpr-0.5\intextsep-\baselineskip\relax}
  \vskip -0.2 in
\end{wrapfigure}

\paragraph{Setup.}
We evaluate \dex{} on a 7-DoF Franka Research~3 arm equipped with a 12-DoF RobotEra XHand1 right hand.
The model receives three RGB camera views, proprioception, and fingertip contact forces.
As in DexBench~\citep{dexbench}, target palm poses and fingertip positions are converted into joint commands via \mbox{inverse kinematics (IK).}

We adapt only the hardware-dependent tools and parameters of \dex{}, including those for motion planning and contact detection.
Both \base{} and \mbox{\dex{}} are evaluated under identical hardware and \mbox{evaluation settings.}

\paragraph{Tasks.}
We design two tasks that require precise positioning and collision avoidance (\cref{fig:physical-transfer}).
In \emph{Shelf Placement}, the robot places a box between two stacks without disturbing surrounding objects.
In \emph{Peg Insertion}, the robot must insert a peg into the matching opening and release it. The shape of the peg varies across trials.
We run each task five times per harness.

\paragraph{Results.}
The mean success rate rises from 40\% with \base{} to 70\% with \dex{} (\cref{tab:physical-transfer}). With \dex{}, the robot succeeds in all five \emph{Shelf Placement} trials and two of the five \emph{Peg Insertion} trials.

In both tasks, the model draws on skills learned during post-training on DexBench.
In all five \mbox{\emph{Shelf Placement}} trials, the model consults \texttt{shelve\_carton.md}, which describes how to leave enough room to withdraw the hand after releasing a carton.
Although \emph{Peg Insertion} has no direct counterpart in DexBench, the model consistently selects \texttt{plug\_connector.md}, a skill developed for inserting a connector into a socket. Like the connector, the peg must be aligned with its opening in both position and orientation.
These examples suggest that the model can reuse skills learned on DexBench when new tasks require similar motions, even on a different robot.
See \cref{app:real} for experimental details and \mbox{\cref{app:qualitative-real-robot} for additional examples.}

\section{Discussion}\label{sec:discussion}
\paragraph{Action models and agentic direct control.}
Many recent advances in robotic manipulation rely on action models trained on large collections of robot trajectories~\citep{pi0,dreamzero}.
In agentic direct control, a frontier model specifies robot actions through tool calls without invoking a separate action model~\citep{unexpected,astranomy,galbot}.
Our results show that, with a suitable harness, agentic direct control is effective even for dexterous manipulation.

One advantage of agentic direct control is its flexibility across observation and action interfaces.
The robots in our transfer experiments differ in their kinematics, camera configurations, and even the number of hands.
Despite these differences, the instructions and skills learned on DexBench~\citep{dexbench} can be reused on both HandsOn~\citep{handson} and a real-world robot without further training.
Such transfer can be difficult for action models trained with fixed observation and action interfaces.

Agentic direct control currently incurs substantial inference costs and latency~\citep{unexpected,astranomy}.
Both are likely to decrease as frontier models become more efficient.
Harness learning offers another way to address this limitation. For instance, we could optimize the harness in a simulator that continues to run while the model reasons.
The model might then learn to anticipate changes in the environment during inference and plan its actions accordingly. We leave this investigation to future work.

\Needspace{14\baselineskip}
\begin{wrapfigure}[12]{r}{0.435\linewidth}
  \centering
  \includegraphics[width=\linewidth]{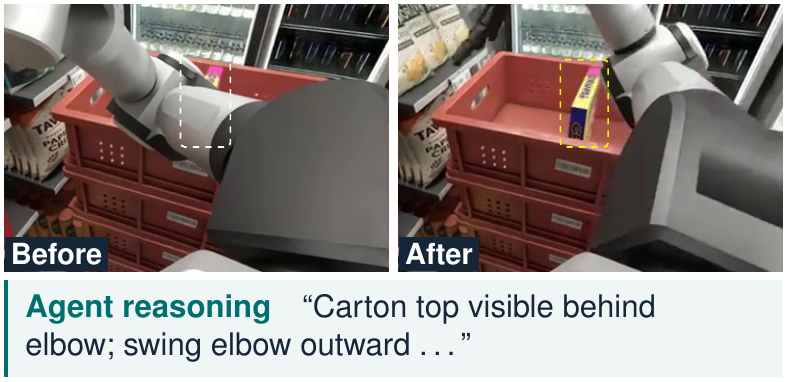}
  \captionsetup{skip=4pt}
  \caption{\textbf{Adjusting arm posture to improve visibility.}
  Dashed boxes mark the target region in the left head camera view before and after the robot moves its elbow outward.}
  \label{fig:elbow-ik}

\end{wrapfigure}

\paragraph{How far can agentic direct control go?}
In DexHarness, the model specifies a target wrist pose and fingertip positions for each hand. An inverse kinematics (IK) solver determines the corresponding joint configuration.
The same wrist pose, however, can often be achieved with the elbow in different positions.
The choice of elbow position, in turn, can affect what the model sees through the robot's cameras.

In a pilot experiment on the carton shelving task in DexBench (R3), we allow the model to adjust the parameters of the IK solver.
In the example shown in \cref{fig:elbow-ik}, the robot's arm partially obscured the carton.
The model adjusted the IK parameters to move the elbow outward, bringing more of the carton into view.
This example illustrates how the design of the harness can unlock the potential of frontier models for robotic manipulation.
How much further we can extend agentic direct control through harness design remains to be explored.

\section{Conclusion and Limitations}
\label{sec:conclusion}

We introduced \dex{}, a generalist harness for dexterous manipulation.
Through two stages of harness learning, \emph{pre-training} and \emph{post-training}, we trained a single harness capable of performing a wide range of manipulation tasks.
With GPT-6.3 Astra held fixed, the mean success rate across the 15 DexBench tasks increased from 44.7\% with \base{} to 60.7\% after pre-training and 76.3\% after post-training.
\dex{} also transferred to GPT-6.2 Astra, HandsOn, and a real-world robot without further harness training.
Our results demonstrate that the dexterous manipulation capabilities of frontier models depend substantially on the design and training of the harness.

Our work has three main limitations.
First, agentic direct control currently incurs substantial inference costs and latency.
In DexBench, the simulation is paused during inference for both action models and agents using direct control.
Our evaluation therefore does not fully capture the impact of inference latency on real-time control.
As discussed in \cref{sec:discussion}, we expect these constraints to ease in the near~term as frontier models become more efficient. They may be further alleviated by optimizing the harness with real-time control in mind.
Second, our evaluation is limited to a single family of frontier models, and whether harness learning yields similar improvements across different model families remains to be investigated.
Third, while we demonstrate the feasibility of harness optimization using a coding agent, how to make this optimization process more effective and efficient remains an open question.
Despite these limitations, our findings suggest that extending the training paradigm of foundation models to harness learning is a promising approach to enhancing the capabilities of frontier models.

\clearpage
\phantomsection
\addcontentsline{toc}{section}{References}
\begingroup
\setlength{\bibsep}{6pt}
\renewcommand{\bibfont}{\small}

\endgroup

\appendix
\crefalias{subsection}{appendix}
\clearpage
\phantomsection
\addcontentsline{toc}{part}{Appendix}
\section{Harness Pre-Training}
\label{sec:appendix}
\begingroup
\setlength{\parskip}{2.5pt}
\setlength{\topsep}{2pt}
\setlength{\partopsep}{0pt}

\subsection{Training and Validation Protocol}
\label{app:optimization}
\cref{alg:pretrain} outlines the pre-training procedure.
For each task, we use half of the \texttt{Train} scenes to analyze failures and test revisions and reserve the other half for validation.
The coding agent may consult DexBench demonstrations during training.
At inference time, the model receives neither demonstrations nor the evaluator's success signal.

\paragraph{Control setup.}
During pre-training, we use the control settings of \base{}, adapted from Astranomy's agentic harness~\cite{astranomy}.
In each call to \texttt{execute\_goal}, the model chooses a duration of 1--30 control steps at 30~Hz.
We limit the linear speed of each end effector to 0.30~m/s and retain the original simulation time limit for each DexBench task.

\paragraph{Task selection.}
In each round, the coding agent selected two tasks with low success rates and similar rollout durations.
In total, it optimized the harness on six of the 15 tasks.
These involved picking up bags from a moving conveyor~(\db{L1}), pouring water into a glass~(\db{H2}), turning parcels so that their labels face up~(\db{L4}), placing a carton on a shelf~(\db{R3}), packing an invoice~(\db{L3}), and stacking plates or bowls~(\db{H1}).

\paragraph{Optimization budget.}
We allow six hours per round, with up to 40 practice rollouts and 120 scripted simulations.
The coding agent decides how to divide its time among analyzing failures, revising the harness, and testing its revisions.
It may also test the harness on other tasks to check for regressions.

\paragraph{Validation.}
The coding agent may submit up to two candidates per round.
We compare each candidate with the current harness on the same validation scenes for the two selected tasks.
We require a Pareto improvement in success rates, i.e., an increase on at least one task and no decrease on either.
If both candidates qualify, we adopt the one with the higher aggregate success rate.
The coding agent may end the round after the first validation if it considers the improvement sufficient.

\smallskip
\begin{center}
\begin{minipage}{\linewidth}
\hrule\vspace{5pt}
\refstepcounter{harnessalgorithm}\label{alg:pretrain}
\small\textbf{Algorithm~\theharnessalgorithm\quad Pre-training the shared harness}\par
\vspace{3pt}\hrule\vspace{4pt}
\begin{enumerate}[label=\arabic*.,leftmargin=1.65em,itemsep=2pt,topsep=1pt]
\item Evaluate \base{} on all 15 tasks to obtain initial success rates and rollout durations.
\item Select two tasks and examine their rollouts to identify recurring failures.
\item Propose an edit to the shared instructions or tools. If an independent agent identifies a task-specific assumption, revise the edit and resubmit it for review.
\item Run simulations and collect practice rollouts. Repeat steps 3 and 4 as needed before validation.
\item Adopt the best candidate that yields a Pareto improvement. If none qualifies, retain the current harness.
\item Update the selected tasks' scores after each accepted edit. Repeat from step 2 until the budget is exhausted.
\end{enumerate}
\vspace{4pt}\hrule
\end{minipage}
\end{center}

\subsection{General-Purpose Tools}
\label{app:tools}
\input{tables/05-shared-tools}
\endgroup

\Needspace{7\baselineskip}
The model sets \texttt{expect\_touch} separately for each hand so that unexpected contact stops the corresponding arm.
We illustrate the tools in \cref{tab:tools} with one example per DexBench domain.

\begin{itemize}[leftmargin=1.5em,itemsep=6pt,topsep=6pt,parsep=0pt]
\item When retrieving a fork~(\db{H3}), the model uses \texttt{crop} to inspect the head camera view and finds that a knife obscures the tines.
It changes the viewpoint, locates the tips of the tines with \texttt{triangulate}, and uses \texttt{project\_point} to check that the thumb and index finger lie on opposite sides of the fork.

\item To place a roller in a moving box~(\db{M5}), the model gives \texttt{plan\_hand} the position and velocity of an empty compartment.
The tool computes where the hand can intercept it.

\item Before releasing a carton~(\db{L2}), the model uses \texttt{triangulate} to locate the two corners nearest the robot.
It extends both arms until these corners clear the frame of the conveyor.

\item When picking a lime~(\db{R1}), the model sets \texttt{expect\_touch} to \texttt{no} as the hand approaches the tray.
It switches to \texttt{yes} as the fingers descend around the fruit and keeps this setting during the lift.
\end{itemize}

\Needspace{33\baselineskip}
\subsection{General Manipulation Instructions}
\label{app:instructions}
The tools in \cref{app:tools} help the model locate objects and plan hand motions.
\cref{tab:shared-guidance} summarizes the instructions for choosing and maintaining a grasp and for checking the effect of a motion.

\begin{center}
\small
\setlength{\tabcolsep}{7pt}
\renewcommand{\arraystretch}{1.16}
\captionsetup{skip=8pt}
\begin{tabularx}{\linewidth}{@{}>{\raggedright\arraybackslash}p{0.25\linewidth}L@{}}
\toprule
\textbf{Decision} & \textbf{General guidance}\\
\midrule
Choosing a grasp & Choose where to grasp the object based on its shape, how it deforms under pressure, and the motion that follows.\\
\addlinespace[7pt]
Maintaining support & Use a nearby surface or the other hand for support. Transfer the object's weight gradually before letting go.\\
\addlinespace[7pt]
Checking stability & Check fingertip loads and watch how the object moves relative to the hand. Adjust the grasp if the object slips or rotates unexpectedly.\\
\addlinespace[7pt]
Monitoring progress & If contact occurs earlier than expected or resistance rises without visible progress, ease the load and check the alignment.\\
\bottomrule
\end{tabularx}
\captionof{table}{\textbf{Summary of the general manipulation instructions learned during pre-training.}}
\label{tab:shared-guidance}
\end{center}

\paragraph{Choosing a grasp and maintaining support.}
Consider an invoice lying flat on a table~(\db{L3}).
Even if the model locates the corners precisely, the table leaves no room for the fingers underneath.
The model presses on the top sheet and slides it until two corners extend beyond the table edge.
It can now grasp the sheet from below.
A similar constraint arises when retrieving a can~(\db{R2}).
The shelf initially blocks access to the base, so the model grasps the rim with one hand and lifts the can just enough to clear the shelf lip.
The other hand can then support the base.

\paragraph{Checking stability and monitoring progress.}
A short lift can also reveal whether a grasp is stable.
For instance, the model slips its fingertips under the bottom plate of a stack of three~(\db{H1}) and lifts slightly to see whether all three rims rise together.
In assembly, progress requires one part to move relative to the other.
For a connector~(\db{M2}), the model checks whether the gap to the socket narrows.
For a bolt~(\db{M3}), it checks whether the head advances as the driver turns.
If resistance rises without such progress, the instructions call for easing the load and checking the alignment.

\clearpage
\section{Harness Post-Training}
\label{app:posttraining}

\subsection{Training and Validation Protocol}
\label{app:post-optimization}
Post-training follows much the same procedure as pre-training (\cref{alg:posttrain}).
Since only the skill for the current task changes, the coding agent need not check for regressions on other tasks.

\paragraph{Optimization budget.}
We optimize each skill independently in a single round, allocating approximately $1.5$ times the compute budget of a pre-training round to each task.
The coding agent divides this budget among failure analysis, scripted simulations, practice rollouts, and revisions to the skill.

\paragraph{Validation.}
The coding agent may submit up to four candidates for validation.
We compare each candidate with the current skill on the same validation scenes and adopt the candidate if its success rate is higher.
The coding agent may stop early if it considers the improvement sufficient.

\begin{center}
\begin{minipage}{\linewidth}
\hrule\vspace{5pt}
\refstepcounter{harnessalgorithm}\label{alg:posttrain}
\small\textbf{Algorithm~\theharnessalgorithm\quad Post-training the harness}\par
\vspace{3pt}\hrule\vspace{4pt}
\begin{enumerate}[label=\arabic*.,leftmargin=1.65em,itemsep=2pt,topsep=1pt]
\item Initialize each task with the same pre-trained harness.
\item Analyze rollouts and revise the task-specific skill.
\item Test the revised skill on training scenes.
\item Validate the candidate and retain it if the success rate improves.
\item Repeat steps 2--4 within the compute budget and validation limit, allowing for early stopping.
\item Assemble the resulting skills into a shared library.
\end{enumerate}
\vspace{4pt}\hrule
\end{minipage}
\end{center}

\subsection{Task-Specific Skills}
\label{app:skills}
During post-training, the coding agent often specifies when a procedure applies (\emph{When}), what action to take (\emph{Do}), how to assess the outcome (\emph{Check}), and how to correct the motion if necessary (\emph{Adjust}).
As the two examples below illustrate, task-specific skills also describe how to use the general-purpose tools developed during pre-training (\cref{app:tools}).

\begingroup
\setlength{\fboxsep}{9pt}
\newcommand{\skillpanel}[6]{%
  \par\noindent\colorbox{black!5}{%
    \begin{minipage}{\dimexpr\linewidth-2\fboxsep\relax}
      \small
      \textsf{\textbf{#1.}}\par\vspace{2pt}
      #2\par\vspace{5pt}
      \begin{tabularx}{\linewidth}{@{}>{\sffamily\bfseries}l@{\hspace{1em}}L@{}}
        When   & #3 \\[3pt]
        Do     & #4 \\[3pt]
        Check  & #5 \\[3pt]
        Adjust & #6
      \end{tabularx}%
    \end{minipage}%
  }\par}

\skillpanel{Shelving a carton~(R3)}
  {A carton may come to rest against a neighboring carton before reaching the shelf.}
  {The carton stops moving as it is lowered onto the shelf.}
  {Use \texttt{triangulate} to locate both lower front corners before releasing the grasp.}
  {Compare the height and depth of each corner with its intended position.}
  {If one corner is higher or protrudes farther, lift the carton slightly and correct its orientation. If both corners fall equally short of the target depth, slide the carton farther back.}

\skillpanel{Pouring water~(H2)}
  {Even when the spout is directly above the center of the glass, the water may spill over the rim.}
  {Water begins to flow from the spout.}
  {Maintain the current tilt and observe the stream from the head and wrist cameras.}
  {Examine where the stream crosses the opening of the glass. A stream that appears centered in one view may pass close to the rim in the other.}
  {If the stream approaches the rim, let the flow subside. Choose a horizontal shift that would bring the stream closer to the center of the glass. Use \texttt{project\_point} to check the target position in both views. Then move the jug without changing its tilt.}
\endgroup

\clearpage
\section{Evaluation on DexBench}
\label{app:dexbench}

\subsection{Evaluation Protocol}
\label{app:platforms}
\paragraph{DexBench observations and actions.}
The simulated RB-Y1 has two WUJI hands, two head-mounted cameras, and two wrist cameras, one per hand.
At each turn, the model receives the task description, the four calibrated views, proprioception, the previous command and its measured outcome, and the remaining time.
It can consult earlier views and its own notes.
It has no access to ground-truth object poses, depth maps, segmentation masks, or the evaluator's success signal.
The model specifies a wrist pose and five fingertip targets for each hand.
\cref{tab:tasks} summarizes the physical demands of all 15 tasks.

\begingroup
\setlength{\extrarowheight}{2pt}
\input{tables/08-dexbench-tasks}
\endgroup

\paragraph{Scene selection and scoring.}
For each of the 15 tasks, we draw 20 unseen scenes from the official v1.0 generalization (\texttt{GA}) split.
We combine DexBench's subset selection utilities with stratified sampling to cover a wider range of objects and layouts.
To allow paired comparisons, we evaluate both Astra models on the same 300 initial states at all three stages.
For each model and stage, we report the fraction of successful episodes across all tasks.

\paragraph{Reference action models.}
For each model in \cref{fig:dexbench-stages}b, we compute the success rate over all \texttt{GA} episodes in the published DexBench v1.0 results~\citep{dexbenchresults}.
OpenWAM alpha ranks first at 24.8\%.

\clearpage
\subsection{Task-Level Results}
\label{app:task-results}
\cref{fig:dexbench-stages} summarizes performance across all 15 DexBench tasks.
\cref{fig:ga-task-results} shows the results for each task alongside those of OpenWAM alpha and FastWAM Joint, the two strongest reference action models.
With \actingmodel{}, \dex{} achieves the highest overall success rate.
These gains transfer to GPT-6.2~Astra without further optimization of the harness.

\noindent\begin{minipage}{\linewidth}
\centering
\includegraphics[width=0.90\linewidth]{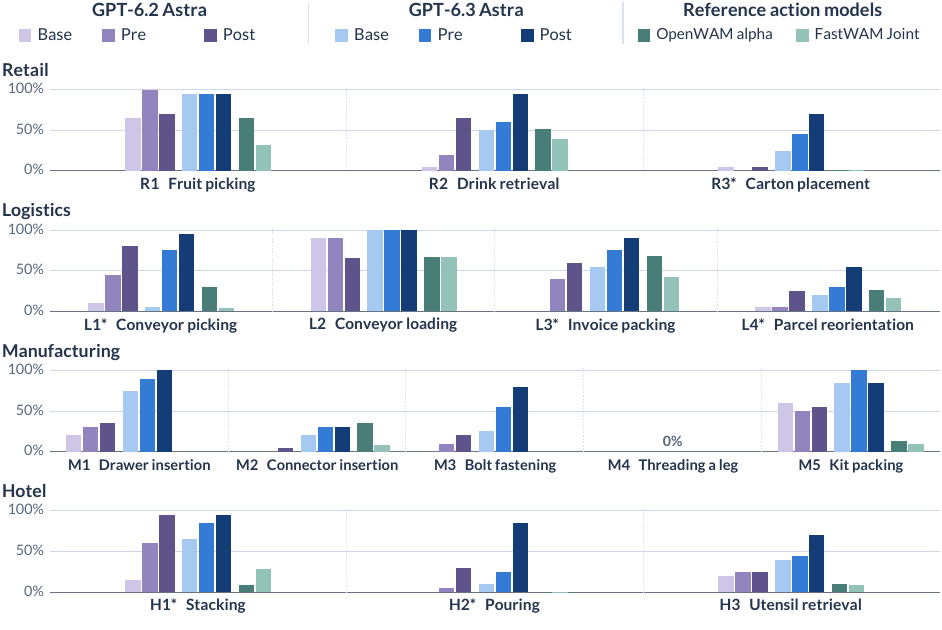}
\captionof{figure}{\textbf{Success rates by task on DexBench.}
Asterisks mark the tasks selected for pre-training.
We evaluate both Astra models on the same \texttt{GA} subset at initialization (\base{}), after pre-training (Pre), and after post-training (Post).
The reference action models are evaluated on the full \texttt{GA} split.}
\label{fig:ga-task-results}
\end{minipage}\par

\subsection{Tool Usage Across Tasks}
\label{app:tool-usage}
\cref{fig:ga-tool-calls} breaks down the domain averages in \cref{fig:tool-use-by-domain} by task.

\begin{center}
\small
\setlength{\tabcolsep}{3pt}
\renewcommand{\arraystretch}{1.07}
\newcommand{\lowcall}[2]{\cellcolor[HTML]{#1}\textcolor{DexInk}{#2}}
\newcommand{\highcall}[2]{\cellcolor[HTML]{#1}\textcolor{white}{#2}}
\begin{tabularx}{\linewidth}{@{}ll*{5}{>{\centering\arraybackslash}X}@{}}
\toprule
\textbf{ID} & \textbf{Task} & \texttt{crop} & \texttt{triangulate} & {\footnotesize\texttt{project\_point}} & \texttt{plan\_hand} & \texttt{plan\_tip}\\
\midrule
\db{R1} & Fruit picking & \lowcall{F6FAFF}{0.25} & \lowcall{DBE9F6}{6.15} & \lowcall{F4F9FE}{0.70} & \lowcall{D9E8F5}{6.45} & \lowcall{F7FBFF}{0.00} \\
\db{R2} & Drink retrieval & \lowcall{F2F8FD}{1.05} & \lowcall{C1D9ED}{11.50} & \lowcall{EBF3FB}{2.65} & \lowcall{E2EEF8}{4.55} & \lowcall{F7FBFF}{0.00} \\
\db{R3} & Carton placement & \lowcall{F3F8FE}{0.85} & \highcall{3A8AC2}{28.35} & \lowcall{F4F9FE}{0.65} & \lowcall{CDE0F1}{9.15} & \lowcall{F4F9FE}{0.65} \\
\midrule
\db{L1} & Conveyor picking & \lowcall{F7FBFF}{0.00} & \lowcall{D7E7F5}{6.90} & \lowcall{F6FBFF}{0.15} & \lowcall{BDD7EC}{12.05} & \lowcall{F7FBFF}{0.00} \\
\db{L2} & Conveyor loading & \lowcall{F7FBFF}{0.00} & \lowcall{CEE1F2}{8.90} & \lowcall{F7FBFF}{0.05} & \lowcall{F0F7FD}{1.45} & \lowcall{F7FBFF}{0.10} \\
\db{L3} & Invoice packing & \lowcall{F7FBFF}{0.05} & \lowcall{4B98CA}{25.80} & \lowcall{F3F8FE}{0.95} & \lowcall{CADEF0}{9.95} & \lowcall{F7FBFF}{0.00} \\
\db{L4} & Parcel reorientation & \lowcall{F7FBFF}{0.05} & \lowcall{CFE1F2}{8.75} & \lowcall{F7FBFF}{0.05} & \lowcall{DCEAF6}{5.80} & \lowcall{B9D5EA}{12.55} \\
\midrule
\db{M1} & Drawer insertion & \lowcall{F5FAFE}{0.50} & \highcall{08306B}{43.20} & \lowcall{F5FAFE}{0.45} & \lowcall{DDEAF7}{5.65} & \lowcall{F7FBFF}{0.00} \\
\db{M2} & Connector insertion & \highcall{084D97}{38.40} & \highcall{0F5AA3}{36.25} & \lowcall{BAD6EB}{12.45} & \lowcall{509CCC}{25.10} & \lowcall{F7FBFF}{0.00} \\
\db{M3} & Bolt fastening & \highcall{083B7B}{41.45} & \highcall{3E8EC4}{27.65} & \lowcall{E7F1FA}{3.35} & \lowcall{CDE0F1}{9.20} & \lowcall{F7FBFF}{0.00} \\
\db{M4} & Threading a leg & \lowcall{CEE0F2}{9.00} & \lowcall{B2D3E8}{13.50} & \lowcall{D1E2F3}{8.30} & \lowcall{CDE0F1}{9.15} & \lowcall{F7FBFF}{0.00} \\
\db{M5} & Kit packing & \lowcall{F3F9FE}{0.80} & \lowcall{ACD0E6}{14.35} & \lowcall{ECF4FB}{2.45} & \lowcall{CCDFF1}{9.50} & \lowcall{F7FBFF}{0.00} \\
\midrule
\db{H1} & Stacking & \lowcall{F7FBFF}{0.10} & \lowcall{A8CEE4}{14.90} & \lowcall{E9F2FB}{3.00} & \lowcall{EEF5FC}{2.05} & \lowcall{F7FBFF}{0.00} \\
\db{H2} & Pouring & \lowcall{569FCE}{24.40} & \lowcall{6EB0D7}{21.25} & \lowcall{F1F7FD}{1.40} & \lowcall{C4DAEE}{11.10} & \lowcall{F7FBFF}{0.00} \\
\db{H3} & Utensil retrieval & \lowcall{ECF4FB}{2.40} & \lowcall{B0D2E7}{13.80} & \lowcall{EEF5FC}{2.05} & \lowcall{D3E4F3}{7.90} & \lowcall{F7FBFF}{0.00} \\
\bottomrule
\end{tabularx}
\captionof{figure}{\textbf{Tool use by task.} We report mean calls per episode for \actingmodel{} with \dex{}.}
\label{fig:ga-tool-calls}
\end{center}

\clearpage
\section{Transfer to New Environments}
\label{app:transfer}

\subsection{HandsOn}
\label{app:handson}

\paragraph{Evaluation setup.}
We evaluate \base{} and \dex{} on the tasks in \cref{sec:handson} without adding HandsOn-specific skills.
The model receives images from the main and wrist cameras, together with palm poses and finger joint positions~\citep{handson,handsonprotocol}.
We adapt the control interface to HandsOn's native action space and retain the DexBench control settings and the original time limit for each HandsOn task.

\paragraph{Task-level results.}
\cref{tab:handson-task-results} provides a breakdown of the results in \cref{tab:transfer} by task.

\begin{center}
\small
\setlength{\tabcolsep}{6pt}
\renewcommand{\arraystretch}{1.18}
\begin{tabular*}{0.88\linewidth}{@{\extracolsep{\fill}}llrr@{}}
\toprule
\textbf{ID} & \textbf{Task} & \textbf{\base{}} & \textbf{\dex{}}\\
\midrule
\db{T14} & Move and Click Mouse & 40\% & 40\% \\
\db{T15} & Open Drawers & 50\% & 60\% \\
\db{T19} & Orient Cup Upright & 80\% & 80\% \\
\db{T21} & Pass Block & 30\% & 70\% \\
\db{T30} & Pour Seasonings & 100\% & 90\% \\
\db{T34} & Roll Ball Through Gate & 60\% & 80\% \\
\db{T37} & Scrub Bottle & 10\% & 20\% \\
\db{T44} & Stack Blocks & 80\% & 100\% \\
\midrule
& \textbf{Mean success rate} & 56.3\% & 67.5\%\\
\bottomrule
\end{tabular*}
\captionof{table}{\textbf{Task-level success rates on HandsOn.} We evaluate each harness on ten episodes per task.}
\label{tab:handson-task-results}
\end{center}

\subsection{Real-World Experiments}
\label{app:real}
\paragraph{Robot and control interface.}
We use a 7-DoF Franka Research 3 arm with a 12-DoF RobotEra XHand1 right hand.
The model receives three RGB views, proprioceptive feedback, and fingertip forces.
An inverse kinematics solver converts the target palm pose and fingertip positions into joint commands.
We adapt the motion planning and contact detection parameters to the physical robot and use the same settings for \base{} and \dex{}.

\begin{wrapfigure}{r}{0.43\linewidth}
  \vspace{-\intextsep}
  \centering
  \includegraphics[width=\linewidth]{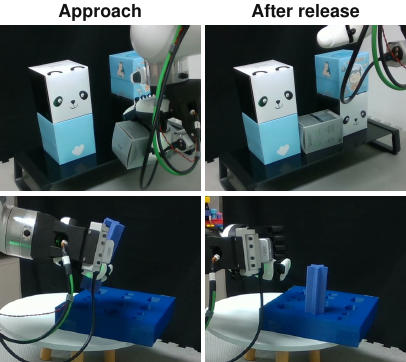}
  \captionsetup{skip=4pt}
  \caption{\textbf{Real-world trials with \dex{}.} The robot places a box between two stacks (top) and inserts a star-shaped peg into the matching opening (bottom).}
  \label{fig:real-world-trials}
\end{wrapfigure}

\paragraph{Task design.}
In \emph{Shelf Placement}, the robot must place a box between two stacks without disturbing either one (\cref{fig:real-world-trials}, top).
Even if the box fits, the hand may have too little room to release it and withdraw.
In all five trials with \dex{}, the model consults \texttt{shelve\_carton.md}, which describes how to leave room for the fingers when shelving a carton in DexBench~(\db{R3}).

In \emph{Peg Insertion}, the robot must insert a peg into the matching opening and release it (\cref{fig:real-world-trials}, bottom).
The shape of the peg varies across trials.
To align the peg with the opening and correct its orientation, the model draws on \texttt{plug\_connector.md}, a skill learned for inserting a connector into a socket in DexBench~(\db{M2}).

\paragraph{Trial protocol.}
We conduct five trials per task with each harness.
\cref{tab:physical-transfer} reports the success rate for each task and the mean across both tasks.

\clearpage
\section{Qualitative Results}
\label{app:qualitative}
We show eight cases in which \actingmodel{} fails with \base{} and succeeds with \dex{}.
For each successful episode, we show the model's observations, tool calls, and actions at selected turns.

\subsection{DexBench}
\label{app:qualitative-dexbench}
\noindent\begin{minipage}{\linewidth}
\centering
\includegraphics[width=\linewidth,height=0.77\textheight,keepaspectratio]{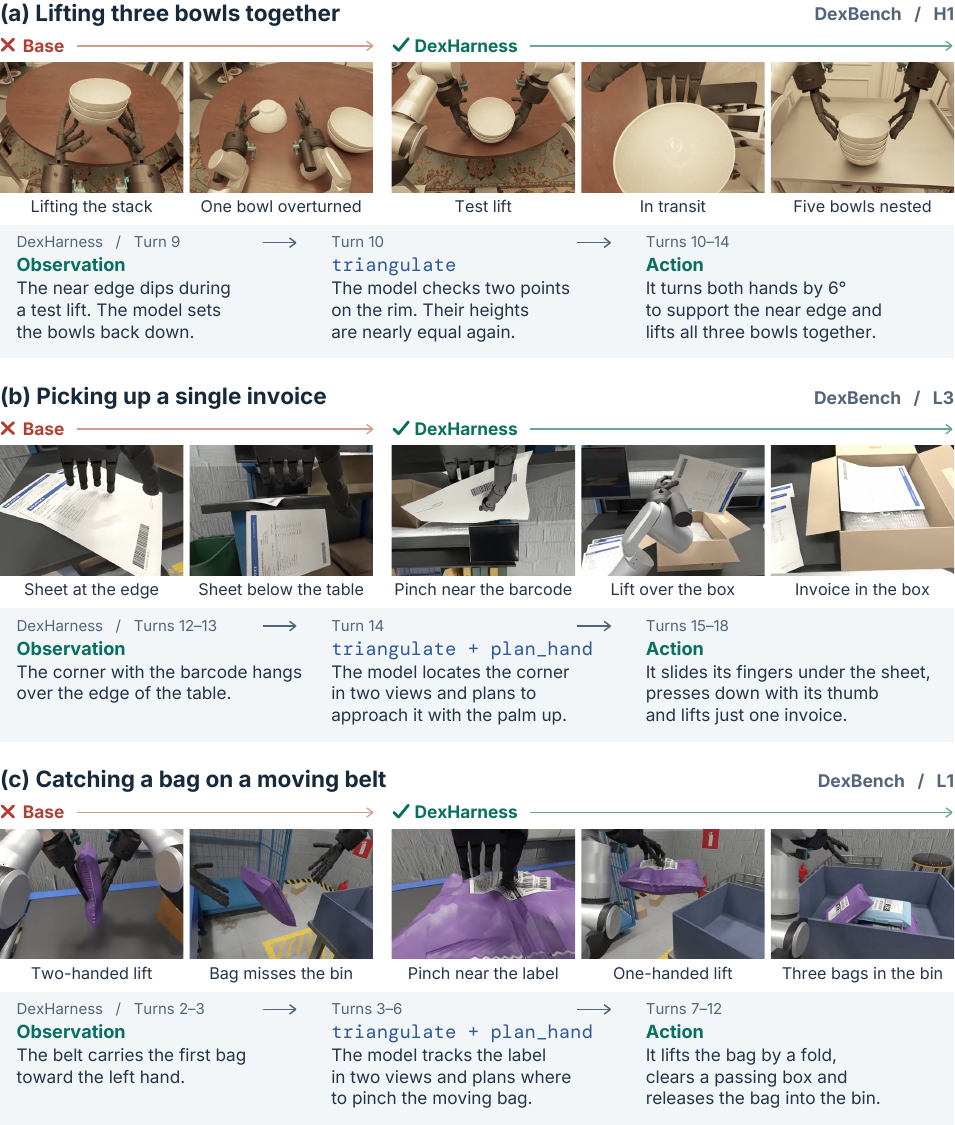}
\captionof{figure}{\textbf{Paired episodes on DexBench.}
In each row, both episodes start from the same \texttt{GA} scene.
With \base{}, (a) one bowl tips over, (b) the invoice slips off the table, and (c) the bag falls outside the bin after a two-handed lift.
With \dex{}, the model adjusts its grasp after a test lift, supports the invoice from below, and lifts the bag with one hand by pinching a fold near the label.}
\label{fig:qualitative-dexbench}
\end{minipage}\par

\clearpage
\subsection{HandsOn}
\label{app:qualitative-handson}
On HandsOn, the model uses \texttt{plan\_hand} to level the receiving palm before a handover and to approach a~cup from above after it slides away (\cref{fig:qualitative-handson}).

\smallskip
\noindent\begin{minipage}{\linewidth}
\centering
\includegraphics[width=\linewidth,height=0.80\textheight,keepaspectratio]{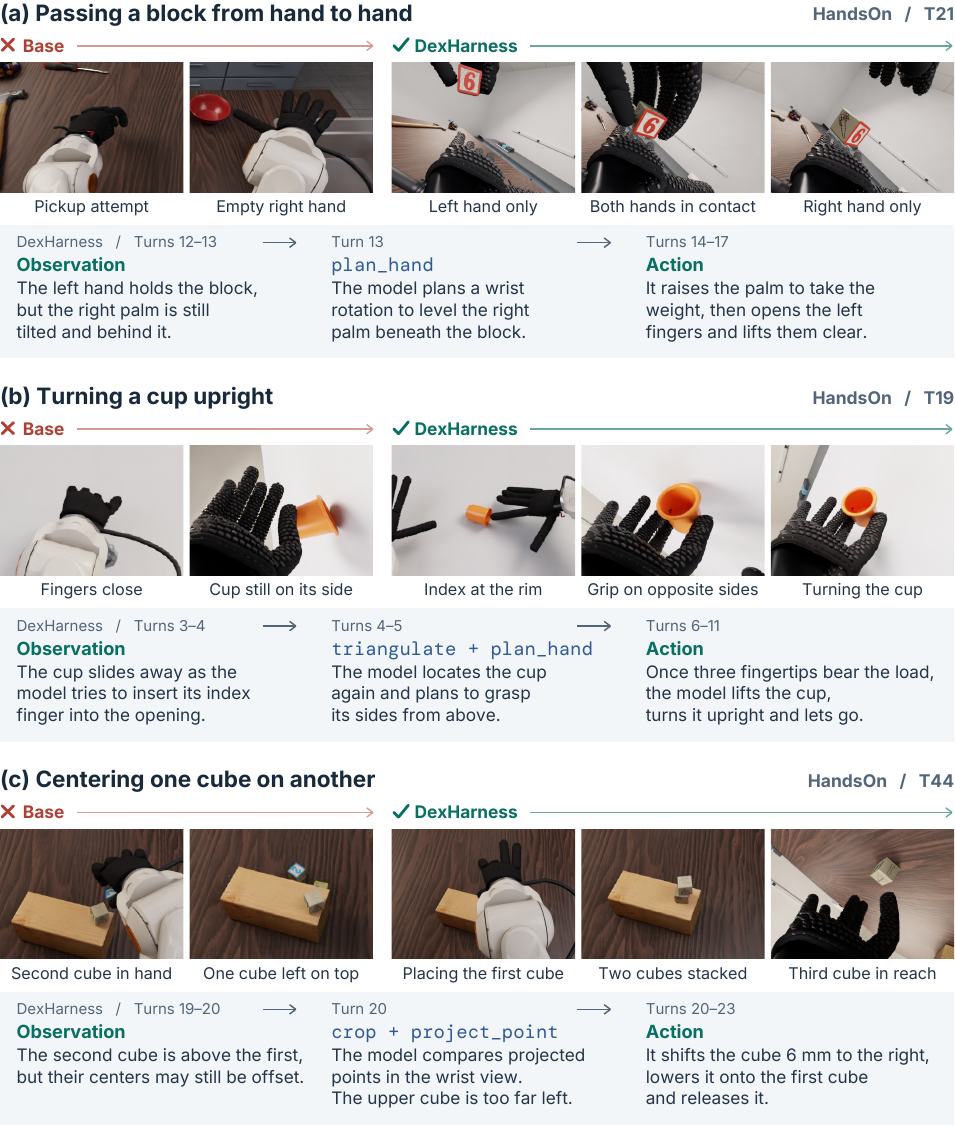}
\captionof{figure}{\textbf{Paired episodes on HandsOn.}
Each pair uses the same seed.
With \base{}, (a) the left hand fails to pick up the block, (b) the cup slips free and stays on its side, and (c) two cubes fall off the stack.
With \dex{}, the model passes the block to the right hand, turns the cup upright, and stacks all three cubes on the base.}
\label{fig:qualitative-handson}
\end{minipage}\par

\clearpage
\subsection{Real-World Robot}
\label{app:qualitative-real-robot}
\cref{fig:qualitative-real-robot} shows paired trials of \base{} and \dex{} on the two tasks in \cref{app:real}.
In each pair, the objects start in the same arrangement.
With \dex{}, the model uses \texttt{triangulate} in both tasks.
In \emph{Shelf Placement}, it locates the lower corners of the box to check the clearance on either side.
In \emph{Peg Insertion}, it locates the lower tip of the peg in 3D.

How can the model tell whether the peg is upright when its upper end is outside the left camera view?
Given the position of the tip, the model uses \texttt{project\_point} to find where a point 15\,cm directly above it would appear in the image.
The line from the tip to this point gives the model a vertical reference against which to check the tilt of the peg.

\smallskip
\noindent\begin{minipage}{\linewidth}
\centering
\includegraphics[width=\linewidth,height=0.80\textheight,keepaspectratio]{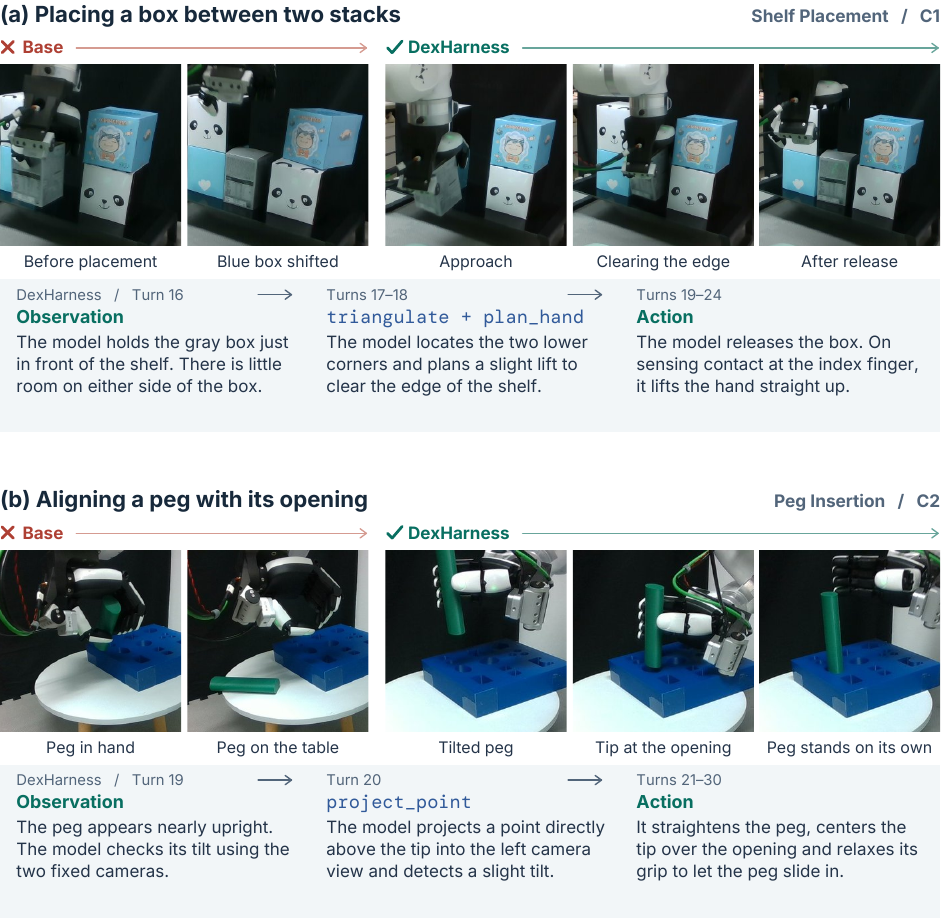}
\captionof{figure}[Paired trials on the real-world robot]{\textbf{Paired trials on the real-world robot.}
C1 and C2 denote the initial object arrangements for the two tasks.
In (a), the gray box reaches the shelf in both trials. With \base{}, the blue box on the right shifts and turns, exposing the top of the white box beneath it.
In (b), the peg slips from the hand with \base{}. With \dex{}, the model straightens the peg, aligns its tip with the opening, and releases it.}
\label{fig:qualitative-real-robot}
\end{minipage}\par

\end{document}

%% file: figures/teaser.tex
\noindent\begin{minipage}{\linewidth}
  \noindent\includegraphics[width=\linewidth]{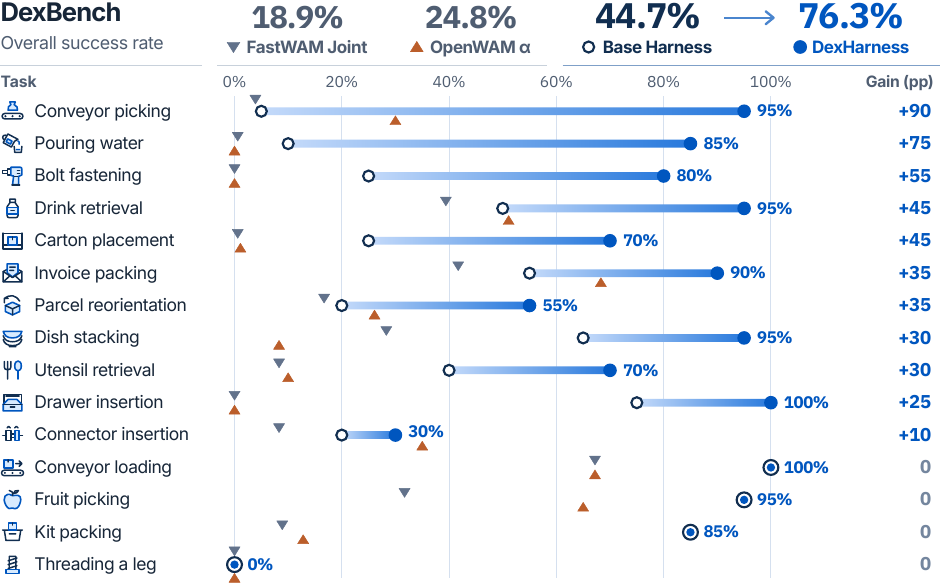}\par
  \captionof{figure}{\textbf{DexBench success rates.}
Even with the Base harness, GPT-6.3 Astra substantially outperforms the two strongest action models in our comparison.
With the model fixed, harness learning raises the mean success rate from 44.7\% to 76.3\%.
Gains are reported in percentage points.
We evaluate all harness variants on the same subset of the generalization split. For both action models, we use published results on the full split.
}
\label{fig:invoice}
\end{minipage}\par

%% file: figures/harness-training.tex
\begin{center}
\begin{minipage}{\linewidth}
\centering
\definecolor{dhInk}{HTML}{1C2333}
\definecolor{dhBorder}{HTML}{BDC4CB}
\definecolor{dhBlue}{HTML}{405C9A}
\definecolor{dhLilac}{HTML}{EFF1FC}
\definecolor{dhGreen}{HTML}{326A3D}
\definecolor{dhSage}{HTML}{EBF5EC}
\resizebox{\linewidth}{!}{%
\begin{tikzpicture}[x=1bp,y=-1bp,line cap=round,line join=round,>=stealth,
  inner sep=0pt,outer sep=0pt,text=dhInk,align=center,
  font=\sffamily\mdseries\fontsize{8.05}{9.35}\selectfont,
  heading/.style={font=\sffamily\bfseries\fontsize{8.5}{9.85}\selectfont},
  emphasis/.style={font=\sffamily\bfseries\fontsize{8.05}{9.35}\selectfont},
  panel/.style={rounded corners=4.5bp,line width=.68bp,fill=white},
  flow/.style={->,line width=.86bp},
  feedback/.style={->,rounded corners=4bp,line width=.8bp,
    dash pattern=on 3.4bp off 2.8bp}]
\path[use as bounding box] (0,0) rectangle (451,111);
\foreach \a/\b/\phase in {58/122/Rollout,140/223/Feedback,239/351/Update,367/447/Evaluation}{
  \draw[draw=dhBorder,line width=.5bp] (\a,8)--(\b,8)
    node[midway,heading,text=dhInk,fill=white,inner xsep=5bp] {\phase};}
\foreach \y/\ink/\tint in {33/dhBlue/dhLilac,82/dhGreen/dhSage}{
  \begin{scope}[shift={(0,\y)}]
    \foreach \a/\b in {58/122,140/223,367/447}
      \draw[panel,draw=\ink!48] (\a,-15) rectangle (\b,15);
    \draw[panel,draw=\ink!78,fill=\tint,line width=.8bp] (239,-15) rectangle (351,15);
    \foreach \a/\b in {122/140,223/239,351/367}
      \draw[flow,draw=\ink] (\a+1.8,0)--(\b-1.8,0);
    \draw[feedback,draw=\ink] (407,16.2)--(407,25)--(90,25)--(90,16.5);
  \end{scope}}
\node[heading,text=dhBlue,align=left,anchor=west] at (4,33) {Model\\training};
\node at (90,33) {Current\\weights};
\node at (181.5,33) {Loss or\\reward};
\node[emphasis,text=dhBlue] at (306,33) {Optimizer takes\\a gradient step};
\node at (407,33) {Updated\\weights};
\node[heading,text=dhGreen,align=left,anchor=west] at (4,82) {Harness\\training};
\node at (90,82) {Current\\harness};
\node at (181.5,82) {Scores and\\execution traces};
\node[emphasis,text=dhGreen] at (306,82) {Coding agent revises\\instructions or tools};
\node at (407,82) {Candidate\\harness};
\begin{scope}[shift={(257,33)},draw=dhBlue,line width=.82bp]
  \draw (-9,-7) .. controls (-6,10) and (6,10) .. (9,-7);
  \fill[dhBlue] (-7.6,-1.85) circle (1.37bp);
  \draw[->,line width=1.05bp] (-4.9,-5.5)--(1.6,1.8);
  \draw[fill=white] (2.9,4.94) circle (1.4bp);
\end{scope}
\begin{scope}[shift={(252.5,82)},scale=.8,draw=dhGreen,line width=.77bp]
  \draw[rounded corners=1.5bp,fill=white] (-8,-9) rectangle (5,9);
  \draw (-5,-5.6)--(1.8,-5.6) (-5,-2.8)--(.3,-2.8) (-5,0)--(-1.7,0);
  \draw[fill=dhGreen!17] (-2.9,7.9)--(-1.9,4.1)--(7.9,-5.7)--(10.7,-2.9)--(.9,6.9)--cycle;
  \draw[fill=white] (7.9,-5.7)--(9,-6.8) [rounded corners=.5bp] --(10,-7.8)--(12.8,-5) [sharp corners] --(10.7,-2.9)--cycle;
  \draw (-1.9,4.1)--(.9,6.9);
\end{scope}
\end{tikzpicture}%
}
\captionof{figure}{\textbf{Model training and harness training.}
Both use feedback from rollouts to guide subsequent updates.
In model training, a gradient-based optimizer updates the model weights to maximize reward (or minimize loss).
In harness training, a coding agent updates the instructions and tools to maximize task performance.}
\label{fig:harness-training}
\end{minipage}
\end{center}

%% file: figures/two-stage-training.tex
\begin{center}
\begin{minipage}{\linewidth}
\centering
\definecolor{dhInk}{HTML}{1C2333}
\definecolor{dhWire}{HTML}{596472}
\definecolor{dhBorder}{HTML}{BDC4CB}
\definecolor{dhBlue}{HTML}{405C9A}
\definecolor{dhLilac}{HTML}{EFF1FC}
\definecolor{dhTeal}{HTML}{216F68}
\definecolor{dhMint}{HTML}{EAF6F4}
\definecolor{dhGreen}{HTML}{326A3D}
\definecolor{dhSage}{HTML}{EBF5EC}
\definecolor{dhAmber}{HTML}{AC5D23}
\resizebox{\linewidth}{!}{%
\begin{tikzpicture}[x=1bp,y=-1bp,line cap=round,line join=round,>=stealth,
  inner sep=0pt,outer sep=0pt,text=dhInk,
  font=\sffamily\mdseries\fontsize{7.55}{8.6}\selectfont,
  heading/.style={font=\sffamily\bfseries\fontsize{8.1}{9.4}\selectfont},
  phase/.style={font=\sffamily\bfseries\fontsize{8.5}{10}\selectfont,
    fill=white,inner xsep=5bp},
  rail/.style={line width=.5bp},
  panel/.style={rounded corners=4.5bp,line width=.68bp},
  item/.style={rounded corners=1.8bp,line width=.44bp},
  branch/.style={draw=dhGreen,line width=.68bp},
  flow/.style={draw=dhWire,line width=.6bp}]
\path[use as bounding box] (0,0) rectangle (451,249);
\draw[rail,dhBlue!64] (4,8)--(209,8);
\draw[rail,dhGreen!64] (242,8)--(447,8);
\node[phase,text=dhBlue] at (106.5,8) {Pre-training};
\node[phase,text=dhGreen] at (344.5,8) {Post-training};

\draw[panel,fill=dhWire!3,draw=dhBorder] (4,45.5) rectangle (80,84.5);
\node[heading] at (42,56) {Base};
\draw[panel,fill=dhLilac,draw=dhBlue!70] (110,20) rectangle (209,110);
\node[heading,text=dhBlue] at (159.5,31) {Pre-trained};
\draw[panel,fill=dhSage,draw=dhGreen!74] (348,20) rectangle (447,110);
\node[heading,text=dhGreen] at (397.5,31) {\dex{}};
\draw[draw=dhAmber,line width=1.35bp,->] (82,65)--(108,65);

\foreach \x/\y/\w in {42/71/64,159.5/96.5/87,397.5/96.5/87}{
  \draw[item,fill=white,draw=dhBorder] (\x-\w/2,\y-7.25) rectangle ++(\w,14.5);
  \node at (\x,\y) {Robot interface};}
\foreach \x/\y/\component in {159.5/45.5/{Shared instructions},159.5/71/{Tools},
    397.5/62.5/{Shared instructions},397.5/79.5/{Tools}}{
  \draw[item,fill=dhLilac!60!white,draw=dhBlue!54]
    (\x-43.5,\y-7.25) rectangle ++(87,14.5);
  \node at (\x,\y) {\component};}

\node[heading] at (280,31) {Task-specific skills};
\draw[branch] (211,65)--(224,65) (224,45.5)--(224,96.5)
  (332,45.5)--(332,96.5);
\foreach \y/\skillname in {45.5/{Conveyor pickup},71/{Bolt fastening},96.5/{$\cdots$}}{
  \draw[branch,->] (224,\y)--(240,\y);
  \draw[item,fill=dhMint,draw=dhTeal!65] (242,\y-7.25) rectangle ++(76,14.5);
  \node at (280,\y) {\skillname};
  \draw[branch] (320,\y)--(332,\y);}
\draw[item,fill=dhMint,draw=dhTeal!65] (354,38.25) rectangle ++(87,14.5);
\node[text=dhTeal] at (397.5,45.5) {Skill library};
\draw[draw=dhGreen,line width=1.1bp,->] (332,45.5)--(346.5,45.5);

\draw[flow,rounded corners=3bp] (397.5,110)--(397.5,119.5)--(79.5,119.5);
\foreach \x in {79.5,225.5,371.5} \draw[flow,->] (\x,119.5)--(\x,128.3);
\draw[panel,draw=dhBorder,fill=white,line width=.55bp] (4,130) rectangle (447,246);
\foreach \x/\setting in {79.5/{DexBench},225.5/{HandsOn},371.5/{Real robot}}
  \node[heading] at (\x,139) {\setting};
\node at (225.5,193.8) {\includegraphics[width=430.7bp]{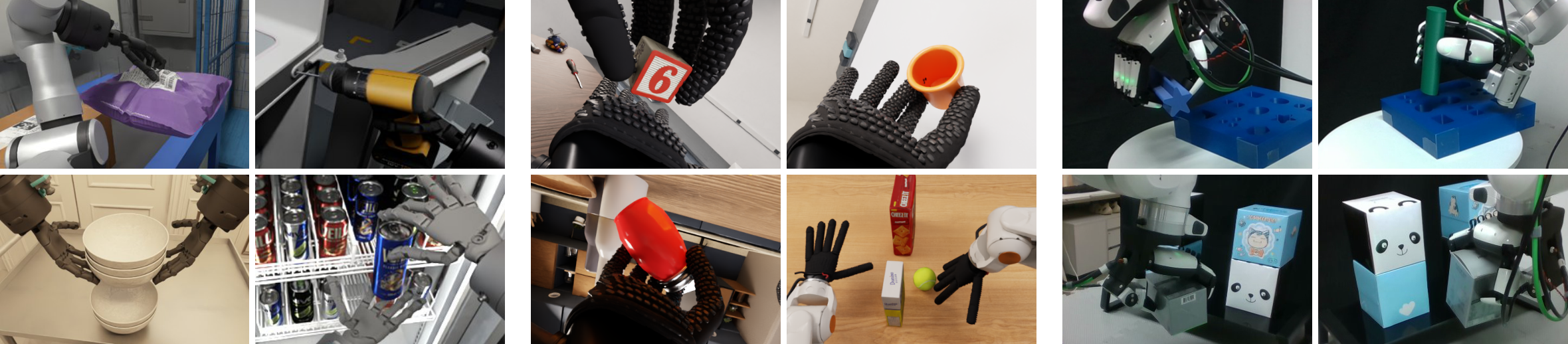}};
\end{tikzpicture}%
}
\captionof{figure}{\textbf{Training a unified harness for dexterous manipulation.}
Pre-training equips the harness with shared tools and instructions, while post-training adds a library of task-specific skills.
Together, these components form DexHarness, a unified harness that supports dexterous manipulation tasks in both simulation and the real world.
}
\label{fig:training}
\end{minipage}
\end{center}

%% file: figures/adaptive-pretraining.tex
\begin{center}
\begin{minipage}{\linewidth}
\centering
\definecolor{dhInk}{HTML}{1C2333}
\definecolor{dhWire}{HTML}{596472}
\definecolor{dhBorder}{HTML}{BDC4CB}
\definecolor{dhBlue}{HTML}{405C9A}
\definecolor{dhLilac}{HTML}{EFF1FC}
\definecolor{dhTeal}{HTML}{216F68}
\definecolor{dhMint}{HTML}{EAF6F4}
\definecolor{dhGreen}{HTML}{326A3D}
\definecolor{dhSage}{HTML}{EBF5EC}
\definecolor{dhAmber}{HTML}{AC5D23}
\resizebox{\linewidth}{!}{%
\begin{tikzpicture}[x=1bp,y=-1bp,line cap=round,line join=round,>=stealth,
  font=\sffamily\mdseries\fontsize{8.3}{9.65}\selectfont,text=dhInk,
  inner sep=0pt,outer sep=0pt,align=center,
  panel/.style={rounded corners=5bp,line width=.74bp},
  stage/.style={font=\sffamily\mdseries\fontsize{8.05}{9.35}\selectfont},
  title/.style={font=\sffamily\bfseries\fontsize{8.5}{9.6}\selectfont},
  head/.style={font=\sffamily\bfseries\fontsize{7.9}{9.35}\selectfont},
  detail/.style={font=\sffamily\mdseries\fontsize{7.45}{8.65}\selectfont,text=dhWire},
  innerflow/.style={->,draw=dhGreen!87,line width=.82bp},
  retry/.style={innerflow,rounded corners=3.7bp},
  update/.style={->,draw=dhBlue,line width=.94bp,rounded corners=5bp,dash pattern=on 3.4bp off 2.8bp},
  note/.style={fill=white,inner xsep=4.5bp,text=dhBlue,font=\sffamily\mdseries\fontsize{8}{9}\selectfont},
  entry/.style={->,draw=dhAmber,line width=1.15bp},
  exit/.style={innerflow,line width=1.15bp},
  pick/.style={panel,draw=dhBlue!73,fill=dhLilac},
  revise/.style={panel,draw=dhGreen!78,fill=dhSage},
  compare/.style={panel,draw=dhTeal!73,fill=dhMint},
  icon/.style={draw=dhTeal,line width=.8bp}]
\newcommand{\dhSelect}[3]{%
\begin{scope}[shift={(#1,#2)},scale=#3,rounded corners=.8bp,line width=.55bp]
  \foreach \i in {-2,...,2} \foreach \j in {-1,0,1}
    \draw[draw=dhBlue!56,fill=white]
      (6.6*\i-2.4,6.6*\j-2.4) rectangle ++(4.8,4.8);
  \foreach \i in {-1,1}
    \draw[draw=dhBlue,fill=dhBlue]
      (6.6*\i-2.4,6.6*\i-2.4) rectangle ++(4.8,4.8);
\end{scope}%
}
\newcommand{\dhEdit}[3]{%
\begin{scope}[shift={(#1,#2)},xshift=-1bp,scale=#3,draw=dhGreen,line width=.8bp]
  \draw[rounded corners=1.5bp,fill=white] (-8,-9) rectangle (5,9);
  \draw (-5,-5.6)--(1.8,-5.6) (-5,-2.8)--(.3,-2.8) (-5,0)--(-1.7,0);
  \draw[fill=dhGreen!17] (-2.9,7.9)--(-1.9,4.1)--(7.9,-5.7)--(10.7,-2.9)--(.9,6.9)--cycle;
  \draw[fill=white] (7.9,-5.7)--(9,-6.8) [rounded corners=.5bp] --(10,-7.8)--(12.8,-5) [sharp corners] --(10.7,-2.9)--cycle;
  \draw (-1.9,4.1)--(.9,6.9);
\end{scope}%
}
\newcommand{\dhReview}[3]{%
\begin{scope}[shift={(#1,#2)},scale={#3*.72},icon,draw=dhGreen]
  \draw[rounded corners=1.7bp,fill=white] (-11,-12) rectangle (6.5,11.5);
  \draw (-7,-8)--(2.5,-8) (-7,-3.5)--(-1,-3.5) (-7,1)--(-4,1) (-7,5.5)--(-4,5.5);
  \draw[line width=1.6bp] (9.2,7)--(14.3,12.1);
  \draw[fill=dhSage,line width=.97bp] (4,2) circle (7.1);
  \draw (1,1.8)--(3.4,4.1)--(7,-.3);
\end{scope}%
}
\newcommand{\dhValid}[3]{%
\begin{scope}[shift={(#1,#2)},scale={#3*.75},icon]
  \draw (0,-11.5)--(0,11.8) (-6.5,11.8)--(6.5,11.8) (-12,-7.9)--(12,-7.9);
  \draw[fill=white] (0,-7.9) circle (2.15);
  \foreach \x in {-10,10}{
    \draw (\x-5.65,3)--(\x,-7.9)--(\x+5.65,3);
    \draw[fill=dhTeal!16] (\x-5.65,3)--(\x+5.65,3)
      .. controls (\x+4.8,8.75) and (\x-4.8,8.75) .. cycle;}
\end{scope}%
}
\newcommand{\dhRobot}[3]{%
\begin{scope}[shift={(#1,#2)},scale={#3*.70},icon,draw=dhGreen]
  \draw (-15,12)--(15,12);
  \draw[fill=white,rounded corners=1bp] (-14,8) rectangle (-2,12);
  \draw[fill=white] (-11.5,8)--(-11.5,-4)--(-7,-4)--(-5.5,8)--cycle;
  \draw[line width=4bp] (-9,-4.5)--(3,-11)--(10,-6);
  \draw[white,line width=2.45bp] (-9,-4.5)--(3,-11)--(10,-6);
  \foreach \x/\y in {-9/-4.5,3/-11,10/-6}
    \draw[fill=white] (\x,\y) circle (2.5);
  \draw (10,-3.5)--(10,-2) (5,2)--(5,.1)--(7,-2)--(13,-2)--(15,.1)--(15,2);
  \draw[rounded corners=.6bp,fill=dhGreen!18] (6.3,5) rectangle (13.7,11.9);
\end{scope}%
}
\path[use as bounding box] (0,0) rectangle (451,107);
\draw[pick] (4,14) rectangle (68,66);
\draw[revise] (84,4) rectangle (345,88);
\draw[compare] (372,10) rectangle (447,70);
\draw[entry] (69.6,40)--(82.3,40);
\dhSelect{36}{33}{1}
\node[stage] at (36,53) {Select $M$ tasks};
\node[title,text=dhGreen] at (214.5,14.8) {Revise harness};
\dhEdit{112}{40}{1}
\dhReview{173}{40}{1}
\dhRobot{234}{40}{1.03}
\foreach \a/\b in {128/158,188/218}
  \draw[innerflow] (\a,40)--(\b,40);
\foreach \x/\stepname in {112/{Propose\\candidate},173/{Independent\\review},234/{Run\\rollouts}}
  \node[stage] at (\x,61) {\stepname};
\draw[draw=dhGreen,line width=1.15bp,fill=dhSage!35!white] (300,40) circle (17.5bp);
\node[head,text=dhGreen] at (300,40) {Refine\\More?};
\draw[innerflow] (250,40)--(280.8,40);
\draw[retry] (300,57.5)--(300,79)--(112,79)--(112,71.7);
\node[head,text=dhGreen,fill=dhSage,inner xsep=4bp] at (207,79) {Yes};
\draw[exit,dash pattern=on .55bp off 2.1bp] (317.5,40)--(370.3,40);
\node[head,text=dhGreen] at (358.5,33.2) {No};
\dhValid{409.5}{25.6}{1}
\node[title] at (409.5,44.5) {Compare};
\node[detail] at (409.5,57.5) {on validation scenes};
\draw[update] (409.5,71.8)--(409.5,100)--(36,100)--(36,67.8);
\node[note] at (222.75,100) {Update scores if accepted};
\end{tikzpicture}%
}
\captionof{figure}{\textbf{Harness pre-training on DexBench.}
In each round, the coding agent selects $M$ tasks ($M=2$ in our experiments) and revises the shared instructions and tools.
A second agent reviews each proposal for task-specific assumptions. The coding agent then uses rollouts on training scenes to determine whether further revisions are needed. Finally, we compare the candidate with the current harness on the same validation scenes.}
\vskip +0.1in
\label{fig:curriculum}
\end{minipage}
\end{center}

%% file: figures/dexbench-stages.tex
\begin{center}
\begin{minipage}{\linewidth}
\centering
\definecolor{StageStart}{HTML}{A5C9F1}
\definecolor{StagePre}{HTML}{337BD4}
\definecolor{StageFinal}{HTML}{143D77}
\definecolor{PolicyRef}{HTML}{608A86}
\resizebox{\linewidth}{!}{%
\begin{tikzpicture}[x=1pt,y=1pt,font=\sffamily\footnotesize,text=DexInk,
    every node/.style={inner sep=0pt},
    dhhead/.style={font=\sffamily\bfseries\small},
    dhkey/.style={anchor=west,font=\sffamily\fontsize{7.6}{9}\selectfont},
    dhvalue/.style={anchor=south,fill=white,inner xsep=.8pt,inner ysep=.5pt,font=\sffamily\bfseries\fontsize{8.4}{10}\selectfont},
    dhpolicy/.style={anchor=north,align=center,font=\sffamily\fontsize{7.4}{8.6}\selectfont}]
  \path[use as bounding box] (-26,-38) rectangle (429,130);
  \foreach \pos/\shadecolor/\legendtext in {4/StageStart/Base,41/StagePre/After pre-training,117/StageFinal/After post-training}{
    \fill[\shadecolor,rounded corners=.7pt] (\pos,119.5) rectangle ++(7,7);
    \node[dhkey] at (\pos+10,123) {\legendtext};
  }
  \foreach \pct in {0,20,40,60,80,100}{
    \node[anchor=east,text=DexGray,font=\sffamily\scriptsize] at (-4,\pct*1.08) {\pct\%};
    \draw[DexLine,line width=.38pt] (0,\pct*1.08) -- (189,\pct*1.08);
    \draw[DexLine,line width=.38pt] (207,\pct*1.08) -- (428,\pct*1.08);
  }
  \draw[DexLine,densely dashed] (198,-19) -- (198,128);
  \foreach \pos/\val/\barcolor in {17/19.7/StageStart,45/32.0/StagePre,73/42.3/StageFinal,
      116/44.7/StageStart,144/60.7/StagePre,172/76.3/StageFinal}{
    \fill[\barcolor] (\pos-12,0) rectangle (\pos+12,\val*1.08);
    \node[dhvalue] at (\pos,\val*1.08+2.5) {\val\%};
  }
  \node[anchor=north,font=\sffamily\bfseries\small] at (45,-6) {GPT-6.2 Astra};
  \node[anchor=north,font=\sffamily\bfseries\small] at (144,-6) {GPT-6.3 Astra};
  \foreach \pos/\val in {227/24.8,264/18.9,301/16.5,338/16.0,375/10.9,412/6.7}{
    \fill[PolicyRef] (\pos-12,0) rectangle (\pos+12,\val*1.08);
    \node[dhvalue] at (\pos,\val*1.08+2.5) {\val\%};
  }
  \node[dhpolicy] at (227,-5) {OpenWAM\\alpha};
  \node[dhpolicy] at (264,-5) {FastWAM\\Joint};
  \node[dhpolicy] at (301,-5) {Cosmos3\\Nano};
  \node[dhpolicy] at (338,-5) {RLDX\\1.1};
  \node[dhpolicy] at (375,-5) {\normalsize$\pi_{0.5}$};
  \node[dhpolicy] at (412,-5) {GR00T\\N1.7};
  \draw[DexGray,line width=.45pt] (0,0) -- (189,0) (207,0) -- (428,0);
  \node[dhhead] at (94.5,-31) {(a) DexHarness};
  \node[dhhead] at (317.5,-31) {(b) Reference action models};
\end{tikzpicture}%
}
\captionof{figure}{\textbf{Success rates across the 15 DexBench tasks.}
(a) We evaluate \mbox{GPT-6.2 Astra} and \mbox{GPT-6.3 Astra} at initialization, after pre-training, and after post-training using the same 20 unseen GA scenes per task.
(b) We report the overall success rate of each reference action model on the full GA split \mbox{using results from the \href{https://dexbench.ai/\#leaderboard}{DexBench leaderboard}}.}
\label{fig:dexbench-stages}
\end{minipage}
\end{center}

%% file: figures/tool-use-by-domain.tex
\begin{wrapfigure}[15]{R}{0.4\linewidth}
  \vspace{-\intextsep}
  \centering
  \definecolor{toolink}{HTML}{111B2C}
  \definecolor{toolvalue}{HTML}{08121E}
  \definecolor{toolrule}{HTML}{9CAABC}
  \setlength{\unitlength}{1bp}
  \newcommand{\toolcell}[5]{%
    \put(#1,#2){\makebox(0,0){\textcolor[rgb]{#3}{\rule{36.45bp}{25.2bp}}}}%
    \put(#1,#2){\makebox(0,0){\color{#4}\fontsize{9.6}{11.52}\selectfont #5}}}
  \resizebox{\linewidth}{!}{%
  \begin{picture}(216.6,154.5)
    \fontfamily{lmr}\selectfont\color{toolink}
    \put(1,150.3){\makebox(0,0)[l]{\fontsize{9.2}{11}\selectfont\textbf{Tool}}}
    \fontsize{8.55}{10.26}\selectfont
    \put(83.825,150.3){\makebox(0,0){Retail}}
    \put(121.475,150.3){\makebox(0,0){Logistics}}
    \put(159.125,150.3){\makebox(0,0){Mfg.}}
    \put(196.775,150.3){\makebox(0,0){Hotel}}
    \put(1,141.825){\rule{214.1bp}{.55bp}}
    \put(1,58.425){\textcolor{toolrule}{\rule{214.1bp}{.35bp}}}
    \put(1,1.475){\rule{214.1bp}{.55bp}}
    \fontfamily{lmtt}\fontsize{8.65}{10.38}\selectfont
    \put(1,126.9){\makebox(0,0)[l]{crop}}
    \put(1,100.5){\makebox(0,0)[l]{triangulate}}
    \put(1,74.1){\makebox(0,0)[l]{project\_point}}
    \put(1,43.1){\makebox(0,0)[l]{plan\_hand}}
    \put(1,16.7){\makebox(0,0)[l]{plan\_tip}}
    \fontfamily{lmr}\selectfont
    \toolcell{83.825}{126.9}{0.950173,0.972503,0.994095}{toolvalue}{0.72}
    \toolcell{121.475}{126.9}{0.968627,0.984314,1.000000}{toolvalue}{0.03}
    \toolcell{159.125}{126.9}{0.290980,0.594510,0.789020}{toolvalue}{18.03}
    \toolcell{196.775}{126.9}{0.716186,0.833203,0.916155}{toolvalue}{8.97}
    \toolcell{83.825}{100.5}{0.406997,0.673741,0.834295}{toolvalue}{15.33}
    \toolcell{121.475}{100.5}{0.548235,0.752972,0.866959}{toolvalue}{12.59}
    \toolcell{159.125}{100.5}{0.031373,0.289735,0.570319}{white}{26.99}
    \toolcell{196.775}{100.5}{0.346467,0.632403,0.810673}{toolvalue}{16.65}
    \toolcell{83.825}{74.1}{0.934794,0.962661,0.989173}{toolvalue}{1.33}
    \toolcell{121.475}{74.1}{0.962476,0.980377,0.998032}{toolvalue}{0.30}
    \toolcell{159.125}{74.1}{0.828881,0.893764,0.954725}{toolvalue}{5.40}
    \toolcell{196.775}{74.1}{0.913264,0.948881,0.982284}{toolvalue}{2.15}
    \toolcell{83.825}{43.1}{0.796401,0.872111,0.943899}{toolvalue}{6.72}
    \toolcell{121.475}{43.1}{0.781638,0.862268,0.938977}{toolvalue}{7.31}
    \toolcell{159.125}{43.1}{0.592157,0.777086,0.876432}{toolvalue}{11.72}
    \toolcell{196.775}{43.1}{0.790496,0.868174,0.941930}{toolvalue}{7.02}
    \toolcell{83.825}{16.7}{0.965552,0.982345,0.999016}{toolvalue}{0.22}
    \toolcell{121.475}{16.7}{0.888658,0.933133,0.974410}{toolvalue}{3.16}
    \toolcell{159.125}{16.7}{0.968627,0.984314,1.000000}{toolvalue}{0.00}
    \toolcell{196.775}{16.7}{0.968627,0.984314,1.000000}{toolvalue}{0.00}
  \end{picture}}%
  \captionsetup{skip=5pt}\caption{\textbf{Tool use by DexBench domain.} We report the mean number of calls per episode for \actingmodel{} with \dex{}.
  We omit \texttt{expect\_touch}, set
for every motion command.
  See \cref{app:tool-usage} for counts by task.}
  \label{fig:tool-use-by-domain}
\end{wrapfigure}%

%% file: figures/l1-conveyor.tex
\begin{wrapfigure}[16]{r}{0.33\linewidth}
  \vspace{-\intextsep}
  \centering
  \includegraphics[width=\linewidth,trim=0 56bp 0 27bp,clip]{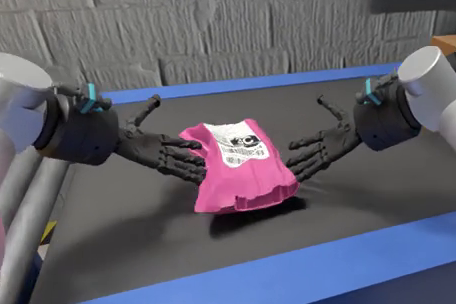}\par
  \nointerlineskip\vspace{2pt}%
  \includegraphics[width=\linewidth,trim=0 21bp 0 40bp,clip]{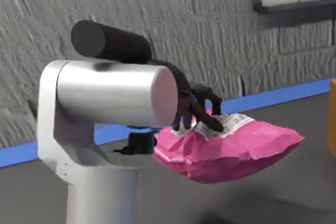}
  \captionsetup{skip=5pt}
  \caption{\textbf{Picking up a bag.} With \textsc{Base}, the model uses both hands (top). After pre-training, it pinches a fold with one hand \mbox{(bottom)}.}
  \label{fig:conveyor-grasp}
\end{wrapfigure}%

%% file: figures/bolt-fastening.tex
\begin{wrapfigure}[18]{r}{0.45\linewidth}
  \vspace{-1.1\intextsep}
  \centering
  \includegraphics[width=\linewidth]{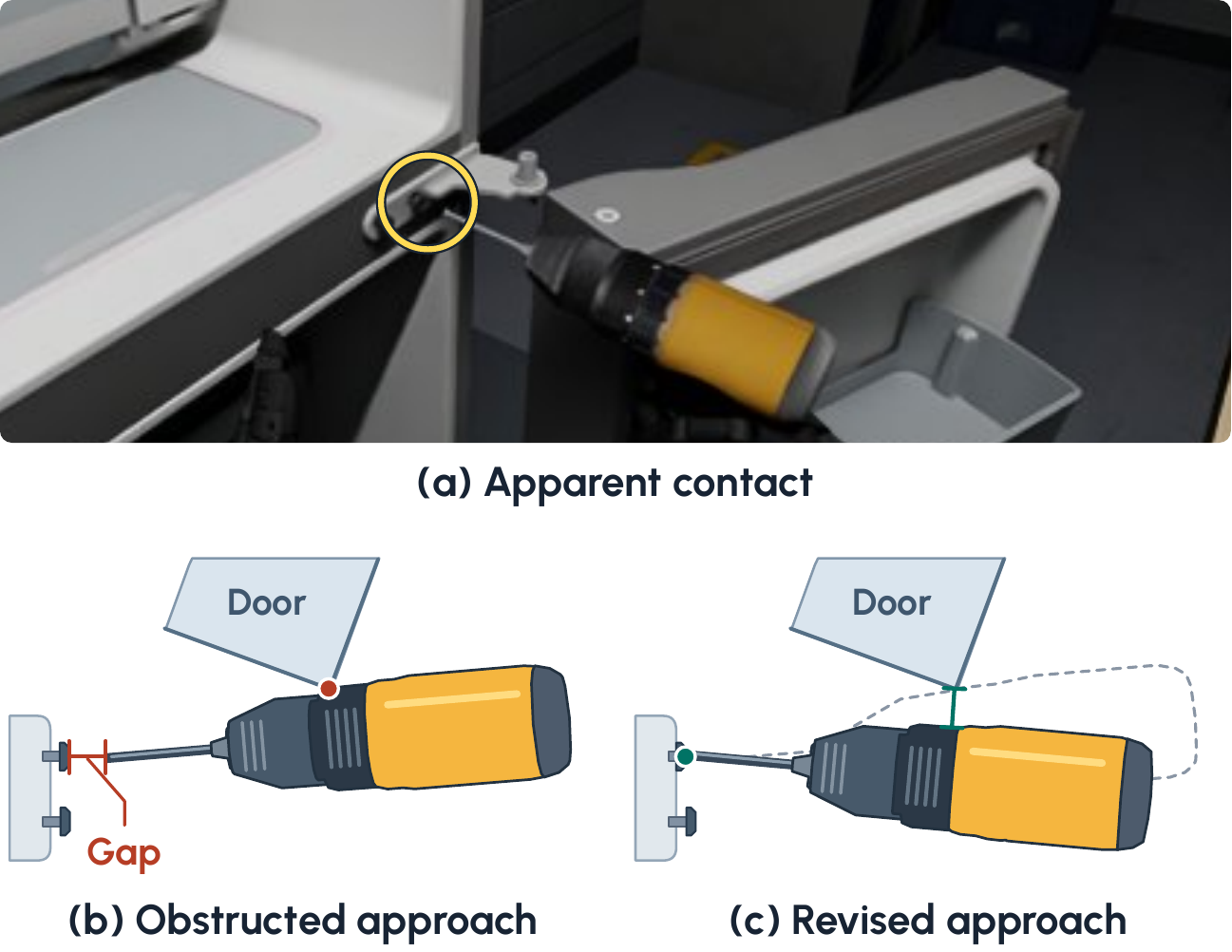}
  \captionsetup{skip=5pt}
  \caption{\textbf{Fastening the outer bolt.}
  The tip appears to touch the bolt in~(a).
  Overhead views reconstructed from simulator data show how the freezer door obstructs the driver~(b) and how a change in approach angle provides \mbox{sufficient clearance~(c)}.}
  \label{fig:bolt-fastening}
\end{wrapfigure}

%% file: tables/04-transfer.tex
\begin{wraptable}[22]{r}{0.310\linewidth}
  \vspace{-\intextsep}
  \centering
  \begin{minipage}{\linewidth}
    \centering
    \includegraphics[width=\linewidth,trim=0 26 0 10,clip]{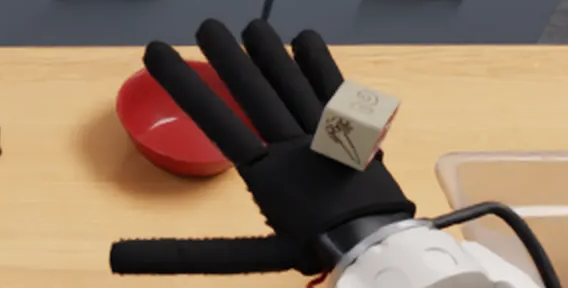}\par
    \nointerlineskip\vspace{2pt}%
    \includegraphics[width=\linewidth,trim=0 14 0 6,clip]{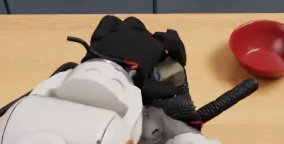}
    \captionsetup{skip=4pt}
    \captionof{figure}{
\textbf{Block handover.} With \base{}, the block rests on the back of the right hand (top). With \mbox{\dex{}}, both hands briefly support the block~(bottom).
    }
    \label{fig:handson-transfer}
  \end{minipage}\par
  \vspace{4pt}
  \small
  \renewcommand{\arraystretch}{1.0}
  \begin{tabular*}{\linewidth}{@{\extracolsep{\fill}}lr@{}}
    \toprule
    \textbf{Harness} & \textbf{Success rate}\\
    \midrule
    \base{} & 56.3\%\\
    \dex{} & \textbf{67.5\%}\\
    \bottomrule
  \end{tabular*}
  \captionsetup{skip=4pt}
\caption{\textbf{Performance on HandsOn.} Mean success rate across eight tasks, evaluated over 10 episodes per task.}
  \label{tab:transfer}
\end{wraptable}%

%% file: figures/robot-grid.tex
\centering
\includegraphics[width=\linewidth]{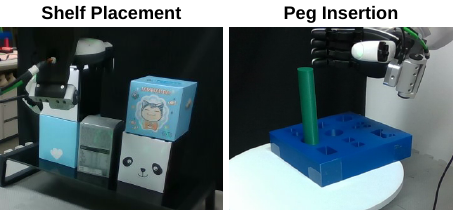}\par
\captionsetup{skip=5pt}
\captionof{figure}{\textbf{Real-world manipulation.}
Successful trials of both tasks with \dex{}.}
\label{fig:physical-transfer}

%% file: tables/05-physical-transfer.tex
\begingroup
  \centering
  \small
  \setlength{\tabcolsep}{0pt}
  \begin{tabular*}{\linewidth}{@{\extracolsep{\fill}}lrrr@{}}
    \toprule
    \textsf{\textbf{Harness}} & \textsf{\textbf{Placement}} & \textsf{\textbf{Insertion}} & \textsf{\textbf{Mean}}\\
    \midrule
    \base{} & 60\% & 20\% & 40\%\\
    \dex{} & \textbf{100\%} & \textbf{40\%} & \textbf{70\%}\\
    \bottomrule
  \end{tabular*}
  \captionsetup{skip=5pt}
  \captionof{table}{\textbf{Real-world robot performance.}
Success rates over five trials per task and harness.}
  \label{tab:physical-transfer}
  \par
\endgroup

%% file: tables/05-shared-tools.tex
\begin{center}
\begin{minipage}{\linewidth}
\small
\renewcommand{\arraystretch}{1.00}
\setlength{\tabcolsep}{5pt}
\captionsetup{skip=8pt}
\begin{tabularx}{\linewidth}{@{}p{26mm}LL@{}}
\toprule
\textbf{Tool} & \textbf{Input} & \textbf{Output or effect}\\
\midrule
\texttt{crop} & A camera view and the bounds of the region of interest. & Enlarges the region up to $8\times$ and maps pixels back to the original view.\\
\addlinespace[4pt]
\texttt{triangulate} & Pixel coordinates of the same point in two calibrated views. & Estimates its 3D position and the distance between the two viewing rays.\\
\addlinespace[4pt]
\texttt{project\_point} & A 3D point in the coordinate frame of the robot's torso. & Reports pixel coordinates, depth, and whether the point lies in each image.\\
\addlinespace[4pt]
\texttt{plan\_hand} & A point fixed relative to the hand, the desired hand orientation, and a target position with optional velocity. & Computes the wrist pose, checks reachability, and estimates the step count.\\
\addlinespace[4pt]
\texttt{plan\_tip} & The dimensions of a box, its support boundaries, and the tipping direction. & Estimates the landing clearance and how far to shift the box before tipping.\\
\addlinespace[4pt]
\texttt{expect\_touch} & Whether each hand should expect contact during the motion. & Stops the motion and returns control to the model on unexpected contact.\\
\bottomrule
\end{tabularx}
\captionof{table}{\textbf{The six tools developed during pre-training.}
The model calls the first five as needed and sets \texttt{expect\_touch} for each hand in every \texttt{execute\_goal} command.}
\label{tab:tools}
\end{minipage}
\end{center}

%% file: tables/08-dexbench-tasks.tex
\begin{center}
\begin{minipage}{\linewidth}
\small
\renewcommand{\arraystretch}{1.12}
\setlength{\tabcolsep}{4pt}
\begin{tabularx}{\linewidth}{@{}lLL@{}}
\toprule
\textbf{ID} & \textbf{Task objective} & \textbf{Manipulation demand}\\
\midrule
\db{R1} & Select fruit from a display & Isolate one object in a pile\\
\db{R2} & Retrieve a drink & Clear neighboring containers\\
\db{R3} & Shelve a carton & Control orientation in a narrow slot\\
\midrule
\db{L1} & Pick bags from a conveyor & Intercept deformable material\\
\db{L2} & Load a package onto a conveyor & Share a load between hands\\
\db{L3} & Pack an invoice & Separate and pinch a single sheet\\
\db{L4} & Deliver parcels label up & Choose an edge for reorientation\\
\midrule
\db{M1} & Insert a detergent drawer & Maintain alignment along a guide\\
\db{M2} & Insert a connector & Align mating surfaces before contact\\
\db{M3} & Fasten bolts with a power driver & Keep the tool seated while turning\\
\db{M4} & Start a leveling leg by hand & Engage a thread with the fingers\\
\db{M5} & Load a kit box & Place the specified part in a receptacle\\
\midrule
\db{H1} & Stack plates or bowls & Release without disturbing the stack\\
\db{H2} & Lift and pour & Keep the spout above the receiving vessel\\
\db{H3} & Extract one utensil & Separate a single item from its neighbors\\
\bottomrule
\end{tabularx}
\captionof{table}{\textbf{DexBench v1.0 tasks.} Task identifiers follow the benchmark~\citep{dataset}. R, L, M, and H denote retail, logistics, manufacturing, and hotel service, respectively.}
\label{tab:tasks}
\end{minipage}
\end{center}

%% file: main.bbl
\begin{thebibliography}{10}
\raggedright
\bibitem{pi0} Kevin Black, Noah Brown, Danny Driess, et al.
\arxivref{2410.24164}{$\pi_0$: A Vision-Language-Action Flow Model for General Robot Control}.
\emph{RSS},~2025.
\bibitem{dreamzero} Seonghyeon Ye, Yunhao Ge, Kaiyuan Zheng, et al.
\arxivref{2602.15922}{World Action Models are Zero-shot Policies}.~\emph{CoRL},~2026.
\bibitem{unexpected} Wenbo Zhang, Kaixuan Wang, Yutao Ouyang, et al.
\arxivref{2609.24170}{An Unexpected Robot Policy: Early Evaluations of GPT-6 Astra on RoboDojo and Beyond}.
\emph{arXiv:2609.24170}, 2026.
\bibitem{astranomy} Jenai Xuning Yang, Ashna Khetan, and Shun Zhang.
\href{https://research.nvidia.com/labs/srl/projects/astranomy/}{Astranomy: An Empirical Study of GPT-6 Astra as a Native Robot Policy}.
\emph{CoRL Late-Breaking Results}, 2026.
\bibitem{dexbench} RLWRLD.
\href{https://github.com/RLWRLD/DexBench/blob/dd7630f87bf8ab34a16ee1ab12bf738836060ff8/docs/Eval_Protocol.md}{DexBench Evaluation Protocol}. Benchmark documentation, revision \texttt{dd7630f}, 2026.
\bibitem{handson} Tianwei Luo, Yiming He, Hongjin Wu, et al.
\arxivref{2610.26765}{HandsOn: A Large-Scale Simulation Benchmark for Generalizable Dexterous Manipulation}.
\emph{ICLR},~2027 (to appear).
\bibitem{meta} Yoonho Lee, Roshen Nair, Qizheng Zhang, Kangwook Lee, Omar Khattab, and Chelsea Finn.
\arxivref{2603.28052}{Meta-Harness: End-to-End Optimization of Model Harnesses}.
\emph{COLM},~2026.
\bibitem{robota} Yunze Liu, Jing Wang, Jin Cao, et al.
\arxivref{2612.13193}{Robota-RSI: Toward Unified Harness Pre-Training, Consolidation, and Post-Training for Robot-Use Agents}.
\emph{arXiv:2612.13193}, 2026.
\bibitem{dataset} RLWRLD.
\href{https://huggingface.co/datasets/RLWRLD/DexBench-datasets/blob/main/multitask/README.md}{DexBench Datasets: Multitask Demonstrations}.
Hugging Face Datasets, 2026.
\bibitem{dexharness} Dongjae Jeon, Hyunseung Kim, and Kangwook Lee.
\href{https://krafton.ai/blog/dexharness/}{DexHarness: Harness Learning for Dexterous Manipulation}.
\emph{KRAFTON AI Research Blog}, December 12, 2026.
\bibitem{whale} Haechan Kim, Yoonho Lee, Gisang Lee, Chelsea Finn, and Kangwook Lee.
\arxivref{2609.00196}{WHALE: A Simple Recipe for Joint Harness-Weight Optimization}. \emph{arXiv:2609.00196}, 2026.
\bibitem{handsonprotocol} HandsOn Team.
\href{https://github.com/TsinghuaC3I/HandsOn/blob/dcdd0f66f9de6221296d2eb650a3b14cd1f59490/leaderboard/README.md}{HandsOn Evaluation Protocol and Policy Interface}. Benchmark documentation,~revision~\texttt{dcdd0f6},~2026.
\bibitem{robocurvetrace} RoboCurve.
\href{https://openai.robocurve.org/gpt-6-astra/runs/transcripts/rig-1_6b47f3c6}{GPT-6 Astra execution trace for block placement}. September 4, 2026.
\bibitem{zhu2018dexterous} Henry Zhu, Abhishek Gupta, Aravind Rajeswaran, Sergey Levine, and Vikash Kumar.
\arxivref{1810.06045}{Dexterous Manipulation with Deep Reinforcement Learning: Efficient, General, and Low-Cost}. \emph{ICRA},~2019.
\bibitem{galbot} Galbot Team (Xuchuan Chen, Xiaoqian Cheng, Yu Deng, et al.).
\arxivref{2609.38537}{Systematically Exploring the Capabilities of GPT-6 Astra as Embodied Policies}. \emph{arXiv:2609.38537}, 2026.
\bibitem{mengharness} Qianyu Meng, Yanan Wang, Liyi Chen, et al.
\href{https://doi.org/10.20944/preprints202604.0428.v4}{Agent Harness for Large Language Model Agents: A Survey}. \emph{Preprints.org}, version 4, 2026.
\bibitem{codexharness} Celia Chen.
\href{https://openai.com/index/unlocking-the-codex-harness/}{Unlocking the Codex Harness: How We Built the App Server}. OpenAI, February 4, 2026.
\bibitem{claudecode} Anthropic.
\href{https://code.claude.com/docs/en/how-claude-code-works}{How Claude Code Works}. Claude Code documentation, accessed December 19, 2026.
\bibitem{bar}
Jacob Morrison, Sanjay Adhikesaven, Akshita Bhagia, Matei Zaharia, Noah A. Smith, and Sewon Min.
\arxivref{2604.18473}{Train Separately, Merge Together: Modular Post-Training with Mixture-of-Experts}. \emph{COLM},~2026.
\bibitem{deepseekv4}
DeepSeek-AI.
\arxivref{2606.19348}{DeepSeek-V4: Towards Highly Efficient Million-Token Context Intelligence}.~\emph{arXiv:2606.19348},~2026.
\bibitem{deepseekv32}
DeepSeek-AI.
\arxivref{2512.02556}{DeepSeek-V3.2: Pushing the Frontier of Open Large Language Models}.
\emph{arXiv:2512.02556},~2025.
\bibitem{mopd}
Wenhan Ma, Jianyu Wei, Liang Zhao, et al.
\arxivref{2606.30406}{MOPD: Multi-Teacher On-Policy Distillation for Capability Integration in LLM Post-Training}.
\emph{arXiv:2606.30406}, 2026.
\bibitem{dexbenchresults}
RLWRLD.
\href{https://dexbench.ai/ga/results_v1.json}{DexBench v1.0: Official Evaluation Results}.
Benchmark results, data revision~\texttt{c8c719c8},~December~8,~2026.
\bibitem{rt2} Anthony Brohan, Noah Brown, Justice Carbajal, et al.
\arxivref{2307.15818}{RT-2: Vision-Language-Action Models Transfer Web Knowledge to Robotic Control}. \emph{CoRL},~2023.
\bibitem{octo} Octo Model Team, Dibya Ghosh, Homer Walke, et al.
\arxivref{2405.12213}{Octo: An Open-Source Generalist~Robot~Policy}.~\emph{RSS},~2024.
\bibitem{ebench} Yifei Yao, Yude Zou, Guanbo Jiao, et al.
\arxivref{2610.35832}{Profiling a Frontier Agent with EBench: From Direct Control to Harness with Policy}. \emph{arXiv:2610.35832}, 2026.
\bibitem{currentdojo} Current Robotics Research Team (Yaxuan Li, Yefei Chen, Zhongyi Zhou, et al.).
\arxivref{2612.19531}{Tabletop Benchmarks Hide the Gap: Evaluating Frontier LLMs on Real Humanoids and Dexterous Hands}. \emph{arXiv:2612.19531}, 2026.
\bibitem{pyrua} Ruiyang Si, Jianxin Bi, Shunyu Yang, et al.
\arxivref{2610.01939}{Fewer Tokens, Better Action: GPT-6 Astra Robot Agents with 14\% Higher Success Rate but 65\% Fewer Tokens}. \emph{arXiv:2610.01939}, 2026.
\end{thebibliography}
